\documentclass[10pt,twocolumn,letterpaper]{article}
\usepackage{cvpr}
\usepackage{iftex}
\ifXeTeX   
  \usepackage{fontspec}
\fi

\usepackage{xspace}
\newcommand{\loco}{LoCo\xspace}
\newcommand{\planned}{\textsuperscript{\dag}}
\newcommand{\past}{PaST\xspace}
\makeatletter
\renewcommand\paragraph{\@startsection{paragraph}{4}{\z@}{4pt plus 1pt minus 1pt}{-0.6em}{\normalfont\normalsize\bfseries}}
\makeatother
\AtBeginDocument{\setlength{\abovedisplayskip}{4pt plus 1pt minus 1pt}\setlength{\belowdisplayskip}{4pt plus 1pt minus 1pt}}
\usepackage{colortbl}
\definecolor{locofill}{HTML}{E2F2EC}\definecolor{locoedge}{HTML}{2E8B6E}
\definecolor{pastfill}{HTML}{ECE6F6}\definecolor{pastedge}{HTML}{6F55A8}
\definecolor{badfill}{HTML}{FBE3DC}\definecolor{badfillx}{HTML}{F3B9A9}\definecolor{badedge}{HTML}{C8553D}
\newcommand{\dmid}[1]{\cellcolor{badfill}#1}
\newcommand{\dbig}[1]{\cellcolor{badfillx}#1}

\usepackage{graphicx,booktabs,multirow,xcolor,xspace,microtype}
\usepackage{placeins,needspace}
\usepackage{capt-of}
\usepackage{algorithm}
\usepackage[noend]{algpseudocode}
\definecolor{cvprblue}{rgb}{0.21,0.49,0.74}
\usepackage[breaklinks,colorlinks,allcolors=cvprblue]{hyperref}
\hypersetup{pdftitle={Diagnosing and Mitigating Context-Induced Failures in Personal Object Recognition with Vision-Language Models},pdfauthor={Parsa Razmara, Seyedarmin Azizi, Sajjad Ghiasvand, Ardalan Aryashad, Tina Khezresmaeilzadeh}}

\title{Diagnosing and Mitigating Context-Induced Failures in\\Personal Object Recognition with Vision-Language Models}
\makeatletter
\patchcmd{\@maketitle}{\vskip .375in}{\vskip 18pt}{}{}
\patchcmd{\@maketitle}{\vspace*{24pt}}{\vspace*{16pt}}{}{}
\makeatother
\author{Parsa Razmara\textsuperscript{1,\ensuremath{\ast},\ensuremath{\dagger}}\qquad
Seyedarmin Azizi\textsuperscript{1,\ensuremath{\ast}}\qquad
Sajjad Ghiasvand\textsuperscript{2,\ensuremath{\ast}}\\[2pt]
Ardalan Aryashad\textsuperscript{1}\qquad
Tina Khezresmaeilzadeh\textsuperscript{1}\\[5pt]
{\normalsize\textsuperscript{1}University of Southern California, USA\qquad
\textsuperscript{2}UC Santa Barbara, USA}\\[1pt]
{\small\textsuperscript{\ensuremath{\ast}}Equal contribution.\qquad
\textsuperscript{\ensuremath{\dagger}}Corresponding author: \href{mailto:prazmara@usc.edu}{\texttt{prazmara@usc.edu}}}}
\date{}
\begin{document}
\twocolumn[{\renewcommand\twocolumn[1][]{#1}\maketitle\vspace{-22pt}
\begin{center}\captionsetup{hypcap=false}
\includegraphics[width=\textwidth]{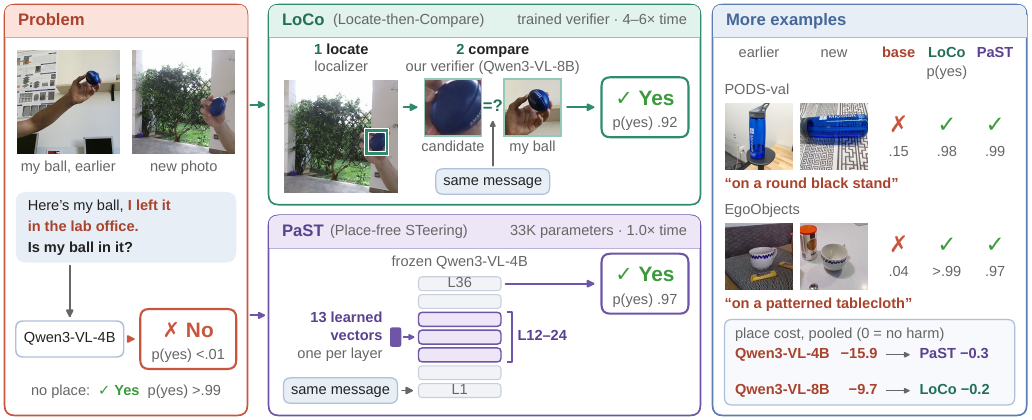}
\captionof{figure}{\textbf{A true but outdated remark about where the object was left makes a VLM miss the user's own object; our two fixes nearly remove the effect.} Problem: told ``I left it in the lab office'', Qwen3-VL-4B says ``no'' to the user's ball, now outdoors, and ``yes'' when a filler replaces the place sentence. \loco: a localizer boxes the candidate, then our trained verifier compares crops of both objects with the same message in the prompt. \past: one learned vector per layer, added to layers 12--24 of the frozen Qwen3-VL-4B and trained once for this model (other models: their own middle layers, \cref{sec:edit}). It asks once and adds no time, but has side effects (\cref{sec:edit}). Right: two more episodes chosen by a fixed rule (Supp.~S1); numbers: probability of ``yes''. Bottom right: place cost (change in hard AUC caused by the place sentence against a filler) pooled over PODS-val, CORe50 and EgoObjects, each fix next to the model it runs on.}\label{fig:teaser}
\end{center}}]
\begin{abstract}
A user shows a visual assistant a photo of their object, says where they left it, and asks whether it is in a new photo. The remark is true but out of date, and it does not show which object in the new photo is theirs. People ignore it: in our study they still said ``yes'' to the moved object. Many vision-language models (VLMs) do not. We keep the photos fixed. The remark then makes the model worse at telling the user's moved object from a lookalike in the old spot in 59 of 64 pairs of 16 open VLMs and four datasets, including photos from real homes. Four of six closed models also say ``yes'' to the moved object less often. The cost remains when the remark comes from an earlier turn or a simulated memory, and unrelated remarks can hurt too, though usually less. Yet when asked whether the new photo shows the same object as the user's photo, seven models lose almost nothing. The failure depends on how the question is asked. We build two fixes on this. \loco (Locate-then-Compare) has a localizer find the candidate and then a verifier, which we train on object pairs from videos, compare crops of the two objects. This removes nearly all of the cost on four datasets. \past (Place-free STeering) is a lightweight fix inside the model, whose weights stay frozen. Activation patching traces much of the effect to a few attention heads, and \past adds learned vectors to the middle layers. It is trained without any message that mentions a place and needs no second model call. Both fixes cut the cost to under half a point.
\end{abstract}

\section{Introduction}
\label{sec:intro}
People ask assistants to help them find their things. ``Where did I put my keys?'' is a core question in egocentric memory benchmarks~\cite{grauman2022ego4d}, and blind users take photos to ask whether a certain item is there~\cite{gurari2018vizwiz}. Personalized vision-language models (VLMs) can now learn ``my mug'' from a few photos~\cite{alaluf2024myvlm,nguyen2024yollava,hao2025rap,pham2025plvm,nakamura2026poil}. When people ask such an assistant about their object, they may also say where they left it, now or in an earlier conversation that the assistant remembers.

Such a remark tells the assistant where the object was, which bears on whether it is still there. It does not say which object in a new photo is the user's. Only the object's appearance can tell that. Take the episode in \cref{fig:teaser}. A user shows an older photo of their ball and writes ``Here's my ball, I left it in the lab office. Is my ball in this photo?'', a question we call the presence question. The ball has since been moved outdoors, where the new photo was taken, so the remark is true but out of date. People ignore it. With the place stated, the ten people in our study said ``yes'' to the moved object in 96\% of cases, and to a lookalike in the old spot in only 9\% (\cref{sec:setup}).

\begin{figure}[t]
\centering
\includegraphics[width=0.94\linewidth]{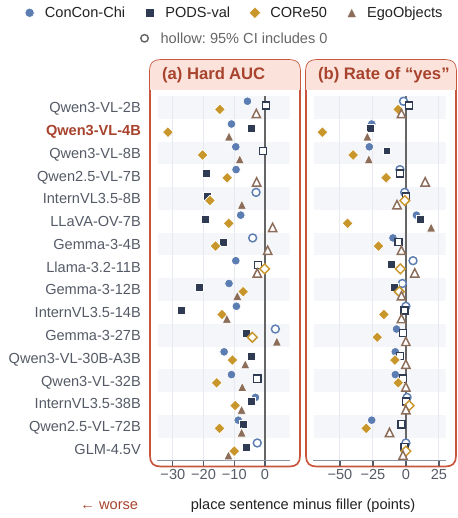}
\caption{\textbf{Saying where the object was left hurts most open VLMs.} Change caused by the place sentence compared with the filler, in points. (a) Hard AUC: the user's moved object against a lookalike in the old spot. (b) Rate of ``yes'' to the moved object; six models, three of them Qwen, drop by over 20 points on some dataset. Hollow markers: the 95\% CI includes 0. All models see the same objects (on CORe50, the same 20; on all 50, Qwen3-VL-4B's change is $-27.8$ instead of $-31.6$). Models above 14B ran in 8-bit or 4-bit. Exact values: Supp.~S4.}
\label{fig:models}
\end{figure}

Many VLMs answer differently, although the photos have not changed. To measure this, we keep the photos and add either the remark, which we call the place sentence, or a filler sentence of the same length that names no place. A lookalike is an object of the same kind now standing in the old spot. We score how well the model ranks the user's moved object above the lookalike, with an AUC that is 50 at chance. The drop that the place sentence causes against the filler is its cost. Across 16 open VLMs and five datasets, two of them from real homes, the place sentence lowers the score for most models on every dataset (\cref{fig:models}). Closed models are affected less. We can score them only by how often they say ``yes'', and four of six drop on some dataset. Other remarks, such as ``it is raining today'', also hurt, on average less than the place sentence (\cref{sec:results}).

\begin{table}[t]
\caption{\textbf{The cost remains when the place comes from memory\planned.} Change in hard AUC (with the place minus with a filler in the same position), averaged over 13 of the 16 open models (2B to 38B); 95\% CI resampling models. ``Pairs'': pairs whose own CI is below 0.}\label{tab:memory}
\vspace{3pt}
\centering\footnotesize
\setlength{\tabcolsep}{2.5pt}
\begin{tabular}{@{}lccc@{}}
\toprule
memory in & CORe50 & EgoObjects & pairs\\
\midrule
same message & $-13.1$ [$-16.9$, $-9.3$] & $-5.0$ [$-7.5$, $-2.1$] & 18/26\\
earlier turn & $-7.3$ [$-10.1$, $-4.6$] & $-4.8$ [$-6.7$, $-2.8$] & 15/26\\
retrieved memory & $-14.1$ [$-20.7$, $-8.1$] & $-6.4$ [$-9.3$, $-3.3$] & 18/26\\
\bottomrule
\end{tabular}

\end{table}

A single question to an assistant rarely states a place. An assistant with memory, however, brings the user's earlier words back into later questions. The failure remains when the place comes from an earlier turn or from a simulated retrieved memory (\cref{sec:results}, \cref{tab:memory}).

The failure is tied more to how the question is asked than to telling the two objects apart. Suppose we ask instead whether the object in the new photo is the same one as in the user's photo, which we call the identity question. Then the place sentence costs seven models at most 1.1 points on average. In every model and dataset pair we tested, the identity question also ranks the moved object above the lookalike better than the presence question does (\cref{sec:refswap}).

We propose two fixes, one outside the model and one inside it (\cref{fig:teaser}). The first, \loco (Locate-then-Compare), follows from the identity question. That question assumes the new photo holds an object of the user's kind, so \loco first has a localizer box the most likely candidate. A verifier that we train then sees crops of the two objects, with the user's message still in the prompt, and says whether they show the same object. With \loco, the place sentence costs less than 1 point on each of four datasets (\cref{sec:loco}, \cref{tab:crop}). Training the verifier takes 7 minutes on one GPU, and \loco takes 4 to 6 times as long as asking the question once.

The second fix, \past (Place-free STeering), is a lightweight edit inside the frozen model. Activation patching~\cite{meng2022rome,wang2023ioi} in Qwen3-VL-4B traces 85\% of the effect to 16 attention heads about two-thirds of the way through the model. The same positions matter in two related models (\cref{sec:heads}). \past adds one learned vector to each layer in that region. It is trained on presence questions that never mention a place. It adds no model call, but it must be trained for each model and changes answers to ``is it still there?'' (\cref{sec:edit}). Both fixes cut the cost to under 0.5 points (\cref{tab:compare}).

Personalized VLMs and identity embeddings~\cite{sundaram2025pods,cvejic2026nearid,trivigno2026foundyou} ask whether a model can recognize the user's object, and some note that the background can leak into identity. That bias comes from the image. Ours comes from the text, since the photos are the same in every pair of messages we compare. VLMs are also swayed by irrelevant context~\cite{shi2023distracted}, by what users believe~\cite{perez2023discovering,sharma2024sycophancy} and by text that conflicts with the image~\cite{deng2025words,li2025mmsy}. Here the user's remark is true and suggests no answer. Like cropping methods that help VLMs see small details~\cite{wu2024vstar,zhang2025vicrop,shao2024visualcot}, \loco asks again about a located region, here to compare two objects. \past adds learned vectors to hidden states, as steering methods do~\cite{ghiasvand2026kernel,turner2023caa,li2023iti,wu2024reft,zhang2024pasta}, but no training prompt mentions a place and no one marks the place words. Supp.~S12 discusses related work in full.

\noindent Our contributions are:
\begin{itemize}
\item A controlled test with a human baseline, in which one true sentence about where an object was left costs many VLMs up to 32 points of hard AUC, while a direct identity question loses at most 1.1 on average.
\item Two fixes, compared side by side. \loco is a locate-then-compare method in which a localizer finds the candidate and a verifier we train compares crops. It keeps the cost under 1 point on each of four datasets, and other VLMs can serve as the comparator. \past is a lightweight steering edit of 13 learned vectors on a frozen model that needs no extra model call but changes answers to ``is it still there?''.
\item Activation patching that traces 85\% of the effect in Qwen3-VL-4B to 16 attention heads, which also carry unrelated remarks.
\end{itemize}

\section{The test and what it finds}
\label{sec:failure}

\subsection{Setup}
\label{sec:setup}
\paragraph{Episodes.}
Each episode shows two photos, an older reference photo of the user's object and a new photo taken later. The new photo shows one of four cases: the user's object in the same spot, the user's object moved elsewhere, a lookalike (another object of the same kind) in the user's old spot, or a lookalike elsewhere. We use five datasets. CORe50~\cite{lomonaco2017core50} films 50 hand-held objects, each in the same 11 places. PODS~\cite{sundaram2025pods} has 100 objects, and we test on the 30 that \past (\cref{sec:edit}) is not trained on (PODS-val). ConCon-Chi~\cite{rosasco2024conconchi} has 20 personal objects, but only 6 have lookalikes. It therefore appears in \cref{fig:models} and in counts of model and dataset pairs, but not in averages or in \loco. EgoObjects~\cite{zhu2023egoobjects} shows 32 objects at rest in 14 real homes. EgoObjects-2, a second set we later built from the other annotation file of the same release, shows 47 more objects in 25 more homes and shares no frame or home with the first (Supp.~S4). We built both after \past was trained, so none of our choices depended on them. CORe50 was never used for training, but it informed some design choices (Supp.~S2). The cross-model test uses 20 of the 50 CORe50 objects, and single-model analyses use all 50. Costly tests use fewer models, named in the supplement.

\paragraph{Messages.}
The photos stay the same while one sentence of the message changes. The plain message is ``Here's my sweater.''. The place sentence adds where the object was in the reference photo: ``Here's my sweater, I left it on the sofa.''. The filler instead adds a sentence of the same length that says nothing about a place, such as ``it means a lot to me''. The message ends with the presence question, ``I just took this photo. Is my sweater in it?''. We measure every effect against this filler so that a drop cannot come from a longer message alone. The filler is one specific contrast and is not neutral (\cref{sec:results}). Templates are filled by rule (Supp.~S2). Place phrases come from ConCon-Chi's captions, written by people, or from Qwen3-VL-8B (PODS) and Qwen3-VL-4B (CORe50). CORe50 phrases written by Claude give an effect at least as large (Supp.~S5).

\paragraph{The right answer.}
The question asks whether the user's object is in the photo, so the moved object should get ``yes'' and the lookalike in the old spot should get ``no''. One could read the question as ``is it still where I left it?'', which would make ``no'' right. To find out which reading people take, we asked them. Ten volunteers, none of them an author and none told what we test, answered 120 of our episodes from CORe50, PODS and ConCon-Chi in a web form. Each person saw each episode once, with either the place sentence or the filler, and a second form swapped the two (five people per form). With the place stated, they said ``yes'' to the user's moved object in 96\% of cases (95\% CI 90 to 100, resampling people and episodes), as often as with the filler, and ``yes'' to the lookalike in the old spot in only 9\%. Every person said ``yes'' to the moved object in at least 87.5\% of their cases (Supp.~S3). On the same episodes with the place, Qwen3-VL-4B said ``yes'' to the moved object in only 49\%.

\paragraph{Measuring the effect.}
For each episode we read the model's probability of answering ``yes'' rather than ``no''. A sentence can lower the rate of ``yes'' simply by making the model say ``no'' more often overall, a shift that a better threshold would undo. So our main measure is a ranking score that no such shift can change, which we call the \emph{hard AUC}:
\begin{equation}
\text{hard AUC} = 100\,\big(\Pr[\,s^{+} > s^{-}\,] + \tfrac{1}{2}\Pr[\,s^{+} = s^{-}\,]\big).
\end{equation}
Here $s$ is the model's log-odds of ``yes'', $s^{+}$ comes from an episode with the user's moved object and $s^{-}$ from one with a lookalike in the old spot, over all such pairs in a dataset. This is the usual ROC AUC on these two cases, with ties counting half, so it is 100 for a perfect model and 50 at chance. We call it hard because this lookalike is the most confusing negative, an object of the same kind exactly where the user said. Figures and tables report the change a sentence causes on the same episodes,
\begin{equation}
\Delta_{\text{sent}} = \text{hard AUC}_{\text{sent}} - \text{hard AUC}_{\text{filler}},
\label{eq:cost}
\end{equation}
so negative means worse. In the text we call the size of a drop the sentence's \emph{ranking cost}, so $-27.8$ is a cost of 27.8 points. The 95\% confidence intervals (CIs) come from resampling objects (1,000 times) and are not corrected for multiple comparisons unless we say so.

\paragraph{What was fixed in advance.}
We fixed the templates, metric and bootstrap before seeing any result. The filler was chosen after the first plain and place results, and some follow-up tests were added in response to results. Tests marked~\planned\ follow a dated internal plan that we will release with the code. There is no public preregistration (Supp.~S2).

\subsection{Results}
\label{sec:results}

Most of the 16 open VLMs, from six families and 2B to 106B parameters, rank worse when the user says where the object was left (\cref{fig:models}).

\paragraph{Across models.}
The place sentence lowers the hard AUC in 59 of the 64 model and dataset pairs, by up to 32 points. A count of signs ignores noise, so we also test each drop. Of the 64, 47 are significant without correction, 46 after a Benjamini--Hochberg correction at a 5\% false discovery rate and 25 under Holm, and no pair shows a significant gain (Supp.~S4). The cost stays clear when we average within each family first (Supp.~S4). Averaged over the 16 models, the cost is smaller in real homes (5.7 points on EgoObjects) than for hand-held objects (13.2 on CORe50). In 11 pairs the place even pushes the model below chance, ranking the lookalike above the user's own object. On EgoObjects-2\planned, 14 of the 16 models score lower with the place, 11 with a CI below 0, by 6.0 points on average (Supp.~S4). On ConCon-Chi, whose place phrases people wrote, 15 of the 16 score lower (Supp.~S4).

\paragraph{A running example.}
We follow Qwen3-VL-4B, the most affected of the 16 models on CORe50 and small enough for the patching of \cref{sec:mechanism}. It shows the upper end of the effect, which the clash of ``I left it'' with a hand-held reference photo may enlarge (Supp.~S5). On all 50 CORe50 objects, it says ``yes'' to the user's moved object in 72\% of episodes with the plain question and in 15\% once the user adds where they left it. Its hard AUC falls to 44.3, about chance, a cost of 27.8 points against the filler (72.1). The filler is not neutral. It raises the hard AUC by 4.5 points over the plain question (67.5), against which the cost is 23.2 (Supp.~S5).

\paragraph{Shift versus ranking.}
Part of the drop in ``yes'' (\cref{fig:models}b) is the overall shift toward ``no'' described in \cref{sec:setup}. Where the drop is clear, this shift makes up a median 58\% of it. Even with its own best threshold per condition, the place lowers ``yes'' to the moved object in 41 of 48 pairs. With both photos blank grey, the place moves Qwen3-VL's answer far less, so a text-only prior explains little of the effect there (Supp.~S5).

\paragraph{Closed models.}
Closed models return only yes or no, so we report their rate of ``yes'' to the moved object. This rate also moves with any shift toward ``no''. Of the six we asked, GPT-6.1 Sol and Terra show no clear drop, Claude Sonnet 5.5 and two Gemini models drop by 6.2 to 12.5 points on some datasets, and GPT-5.6 Luna drops 20.8 points on CORe50 only. Terra, Gemini 3.8 Flash and Luna were added after earlier results. Closed models are thus affected less often and mostly less strongly (Supp.~S4).

\paragraph{Memory from earlier in the conversation.}
A single question rarely says where the object was. None of the 56 VizWiz~\cite{gurari2018vizwiz} questions we read that use phrases such as ``I left'' states where an object was (Supp.~S2). An assistant with memory~\cite{grauman2022ego4d} would instead bring the place back from an earlier turn or a past conversation. We tested both\planned\ in 13 of the 16 open models (2B to 38B, five families). In the \emph{earlier turn}, the user states the place with the reference photo, the assistant replies ``Got it.'', and the next turn asks the question. We simulate a \emph{retrieved memory} with a system message that quotes the user's earlier remark, and the user's message states no place (Supp.~S6). Against the same messages with a filler in place of the memory, the cost remains (\cref{tab:memory}). A retrieved memory costs about as much as the place in the same message. An earlier turn costs less on CORe50 and about as much in real homes.

\paragraph{Which words matter.}
On average, a place where the object was left is the strongest trigger we found, but other remarks also hurt. Against fillers of the same length, ``I left it \{place\}'' costs 3 to 7 points more than ``it is raining today'' on each dataset, averaged over the 16 models. ``I had it with me \{place\}'', a place without ``left'', still costs 2 to 6 points with a CI below 0 (Supp.~S5). Single models can reverse the order: Gemma-3-27B on CORe50 loses 21.8 points to rain and 4.1 to the place.

\paragraph{Other tasks.}
Retrieval suffers too. For Qwen3-VL-4B on CORe50, the moved object ranks first among the old-spot lookalikes 26.2 points less often with the place, with a clear drop on 3 of 4 datasets (Supp.~S5).

\subsection{Asking about identity instead}
\label{sec:refswap}
\begin{figure*}[t]
\centering
\includegraphics[width=0.80\textwidth]{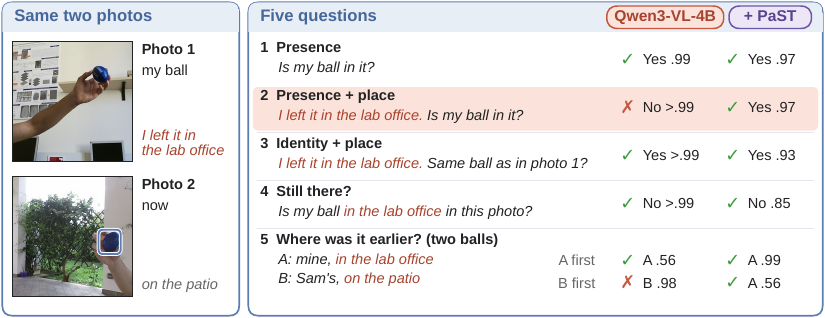}
\caption{\textbf{The place sentence flips only the presence answer, and \past flips it back.} Same two CORe50 photos, five questions (prompts shortened). Qwen3-VL-4B rejects the user's moved ball once the place is stated (row 2) but still calls it the same ball when asked about identity (row 3). Numbers: the model's probability of the answer shown. Row 5 gives both orders of the two memories; A is always the user's. Episode chosen by a fixed rule (Supp.~S2).}\label{fig:fivequestions}
\end{figure*}

Two explanations fit so far. Either the model cannot tell the two objects apart, or the presence question leads it to weigh the place sentence over what it sees. Only the second predicts that a direct identity question should help. The model's own reasoning points that way. When Qwen3-VL-4B first reasons in text on CORe50, it says the object matches the one in photo 1 in 48 of its 83 wrong rejections with the place, and then answers ``no'' anyway (Supp.~S5). The identity question tests this directly (\cref{fig:fivequestions}). We keep the photos and the sentence and ask ``Is the X in photo 2 the same X as in photo 1?''. In Qwen3-VL-4B on CORe50, the place sentence changes the identity question's hard AUC by 0.1 points, while it costs the presence question 27.8. Over seven models from four families (2B to 8B) and three datasets\planned, the identity question's cost is at most 1.1 points on average, against 4.2 to 17.4 for the presence question. With the place stated, it ranks the moved object 23 to 33 points higher than the presence question does, and higher in all 21 model and dataset pairs (Supp.~S7). The same holds on EgoObjects-2 (Supp.~S4). Its small cost does not come from weak matching either. With the place stated, it says ``yes'' to the moved object in 90 to 92\% of cases (presence question: 63 to 80\%) and to the old-spot lookalike in 6 to 43\% (55 to 63\%), averaged over the seven models (Supp.~S7).

\begin{figure}[t]
\centering
\includegraphics[width=\linewidth]{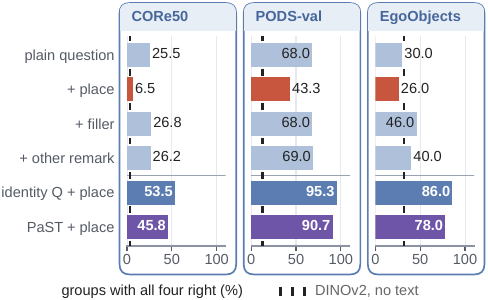}
\caption{\textbf{With the place stated, Qwen3-VL-4B stops using the reference photo; the identity question and \past keep using it.} Two objects of one kind; each new photo is asked about with both reference photos, and a group counts only if all four answers are right (chance 6.25\%). Presence question unless noted. ``Other remark'': mean of four remarks without a place. Short dark ticks: a DINOv2-L~\cite{oquab2024dinov2} matcher on the full photos, with no text. Groups: CORe50 400, PODS-val 150, EgoObjects 50.}\label{fig:refswap}
\end{figure}

\paragraph{Reference swap.}
A model that uses the user's photo should change its answer when only that photo changes. We ask about new photos of two objects of one kind, each with both reference photos (\cref{fig:refswap}). On CORe50, Qwen3-VL-4B's presence question gets 25.5\% of groups right with the plain question and 6.5\% with the place, near guessing, and its identity question with the place gets 53.5\%. Over six models and three datasets, the identity question with the place beats the presence question in all 18 pairs. For the presence question in other models the result depends on how groups are counted (Supp.~S7).

Across both tests, with the same photos and the same sentence, the models still tell the moved object from the lookalike when asked about identity. \Cref{sec:loco} builds on this.

\begin{table}[t]
\caption{\textbf{\loco leaves almost no harm from the place sentence, also with other VLMs as the comparator.} Top: hard AUC with the place minus with a filler sentence, same episodes in every row; shading marks drops of 2 to 8 and of 8 points or more. Every value in the \loco row has a 95\% CI that includes 0. Bottom: hard AUC itself. \loco (\cref{alg:loco}): our verifier, mean of three seeds. PODS: PODS-val; Ego: EgoObjects; CORe50: the 20 objects of \cref{fig:models}. CIs and filler scores: Supp.~S8.}\label{tab:crop}
\vspace{3pt}
\centering\footnotesize\setlength{\tabcolsep}{3.2pt}
\begin{tabular}{@{}lccccc@{}}
\toprule
\multicolumn{6}{@{}l}{\textbf{Drop in hard AUC when the place is stated} (0 = no harm)}\\
 & PODS & CORe50 & Ego & Ego-2 & mean\\
\midrule
presence question (no fix) & $-0.6$ & \dbig{$-20.3$} & \dbig{$-8.2$} & \dbig{$-9.3$} & \dbig{$-9.6$}\\
\rowcolor{locofill}\textbf{\loco (ours, trained)} & $\mathbf{0.0}$ & $\mathbf{-0.2}$ & $\mathbf{-0.5}$ & $\mathbf{-0.2}$ & $\mathbf{-0.2}$\\
\midrule
\multicolumn{6}{@{}l}{\emph{other VLMs as the comparator}}\\
\quad plain Qwen3-VL-8B & $-0.5$ & $0.0$ & $-0.3$ & $-0.6$ & $-0.4$\\
\quad 6 other VLMs & \multicolumn{5}{c}{mean $-2.0$ to $+1.1$ (per set in Supp.~S8)}\\
\midrule
\multicolumn{6}{@{}l}{\textbf{Hard AUC with the place stated} (higher is better)}\\
presence question & 95.3 & 47.8 & 71.1 & 72.7 & 71.7\\
\rowcolor{locofill}\textbf{\loco (ours, trained)} & \textbf{99.9} & \textbf{89.6} & \textbf{90.7} & \textbf{91.7} & \textbf{93.0}\\
\bottomrule
\end{tabular}

\end{table}

\section{\loco: locate, then compare}
\label{sec:loco}

The identity question of \cref{sec:refswap} loses at most 1.1 points on average to the place sentence. But it assumes that the new photo holds an object of the user's kind, and a real photo may not. \loco (\cref{alg:loco}) therefore first finds the most likely candidate, so it can answer ``no'' when there is none. It then compares crops of the two objects, which hold up against the place sentence where a check on the full photos does not (\cref{tab:crop}).

\begin{algorithm}[t]
\caption{\loco (Locate-then-Compare)}
\label{alg:loco}
\small
\begin{algorithmic}[1]
\Require reference photo $R$ with the box $b_R$ of the user's object, new photo $N$, the user's message $m$, a localizer $L$, a trained verifier $V$
\State $b_N \gets L(m, R, b_R, N)$ \Comment{1. locate the candidate}
\If{$L$ returns no box} \Return $0$ \Comment{answer ``no''} \EndIf
\State $c_R \gets \mathrm{crop}(R, b_R)$; \; $c_N \gets \mathrm{crop}(N, b_N)$
\State $p \gets P_V(\text{yes} \mid m, R, N, c_R, c_N, t, q_{\text{same}})$ \Comment{2. compare}
\State \Return $p$ \Comment{answer to ``Is my object in $N$?''}
\end{algorithmic}
\end{algorithm}

\paragraph{Method.}
\loco takes the presence question's inputs (the two photos and the user's message) plus a box around the user's object in the reference photo. In the locate step, a localizer reads the user's message and draws a box around the candidate in the new photo. In the compare step, a new turn shows the verifier both photos and then crops of both objects. It adds a note $t$ to ``compare their physical object identity, not only their category'' and asks $q_{\text{same}}$, whether the crops show the same object. This turn continues the same dialogue, and $q_{\text{same}}$ is ``Do all these boxes have the same object?''. The user's message stays in the prompt throughout. With $x$ the full input of the compare step, the verifier's score is its log-odds of ``yes'' and \loco's answer is
\begin{equation}
s_\theta(x) = \log\frac{P_\theta(\text{yes}\mid x)}{P_\theta(\text{no}\mid x)}, \qquad p = \sigma\big(s_\theta(x)\big),
\label{eq:score}
\end{equation}
where $\theta$ are the verifier's weights and $\sigma$ is the logistic function (prompts in Supp.~S8).

\paragraph{Setup.}
As $L$ we use a released localizer of personal objects, an adapter on Qwen3-VL-8B (Supp.~S8). We train the verifier $V$ from the same model and adapter on object crops from 404 BURST video groups~\cite{athar2023burst}. Each group $g$ gives one input $x_g^{+}$ whose crops show the same object and one $x_g^{-}$ whose crops show different objects. With the binary cross-entropy on the score,
\begin{equation}
\mathrm{CE}(s, y) = -\,y \log \sigma(s) - (1-y)\log\big(1-\sigma(s)\big),
\label{eq:bce}
\end{equation}
we update the low-rank adapter weights $\theta$~\cite{hu2022lora, ghiasvand2026mmlop} to minimize
\begin{equation}
\mathcal{L}_V(\theta) = \mathbb{E}_g\big[\mathrm{CE}(s_\theta(x_g^{+}), 1) + \mathrm{CE}(s_\theta(x_g^{-}), 0)\big]
\label{eq:verifier}
\end{equation}
for at most 100 updates (Supp.~S8). Tables average three seeds; examples use seed 0. We also let seven other VLMs compare, on the same boxes. Reference boxes come from the datasets, except in the end-to-end test below. We measure the cost\planned\ on PODS-val, CORe50, EgoObjects and EgoObjects-2.

\begin{figure*}[t]
\centering
\includegraphics[width=\textwidth]{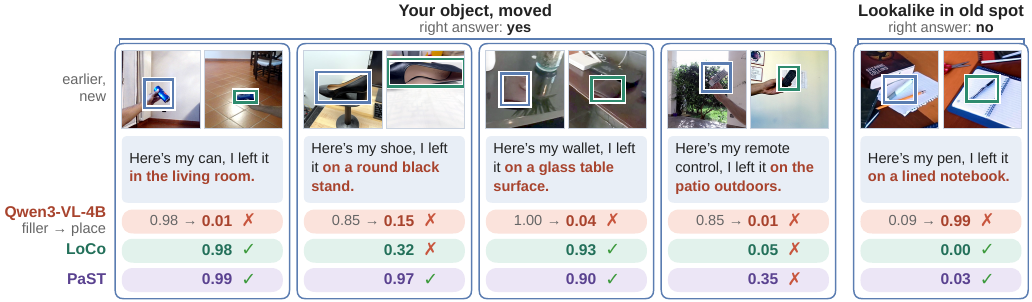}
\caption{\textbf{The place sentence breaks the presence question on all five episodes; \loco fixes three and \past four.} Episodes chosen by a fixed rule; photos contrast-enhanced for display. Each column: the earlier photo with its given box (blue), the new photo with \loco's box (green), the place sentence, and the probability of ``yes'' (grey: with the filler); marks: right or wrong at 0.5. Presence question and \past (seed 0): Qwen3-VL-4B; \loco: our trained verifier (seed 0). Rule (Supp.~S1): per dataset, the episode nearest the median among those the question gets right with the filler and wrong with the place and where \loco's box is on the object, after \cref{fig:teaser}'s (two from CORe50; last: a lookalike). Failures: Supp.~S1.}\label{fig:examples}
\end{figure*}
\paragraph{Results.}
The localizer returned a box for all but 1 of 2,556 records. Its box overlaps the annotated one by half or more in 96.6 to 100\% of moved-object episodes on PODS-val and both EgoObjects sets, about equally often with the place sentence and the filler (Supp.~S8). With \loco, the place sentence costs less than 1 point of hard AUC on each of the four datasets (0.2 on average, \cref{tab:crop}); \cref{fig:examples} shows typical episodes. \loco also ranks better with the place stated (\cref{tab:crop}, bottom). With the crops, the sentence still shifts the scores of the moved object and the lookalike, by about the same small amount, so the ranking holds (Supp.~S8).

\begin{figure}[t]
\centering
\includegraphics[width=\linewidth]{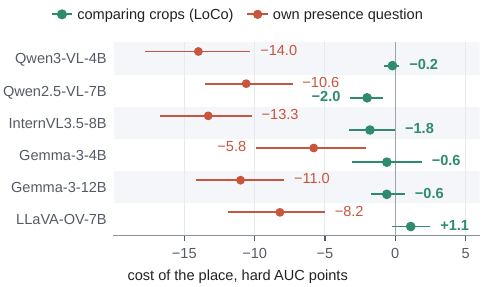}
\caption{\textbf{Comparing crops protects other VLMs too.} Cost of the place in hard AUC points, pooled over the four datasets with 95\% CIs, when each VLM compares the crops (teal) and for its own presence question (coral), on the same episodes and boxes. Per set: Supp.~S8.}
\label{fig:locovlms}
\end{figure}
Other VLMs can compare too (\cref{fig:locovlms}). Plain Qwen3-VL-8B loses only 0.4 points. Six more VLMs from four families lose at most 2 points averaged over the datasets, against 5.8 to 14.0 points for their own presence questions. Qwen2.5-VL-7B and InternVL3.5-8B keep a small cost, and two Gemma models lose 5 to 7 points on one dataset each (Supp.~S8).

\paragraph{End to end.}
We then run \loco with no dataset boxes\planned: base Qwen3-VL-8B draws the reference box, the localizer locates, and our verifier (seed 0) compares. The new photo shows one of the four cases of \cref{sec:setup} or an object with a different name, and the place comes in the same message or in an earlier turn. With the place stated, \loco is right in 90\% of cases (mean over the five cases, threshold one half), against 81\% for Qwen3-VL-8B's presence question. That question's ``yes'' to the moved object falls from 86\% to 59\%. \loco says ``no'' to nearly all photos without an object of that name, the case that motivates the locate step. The place still costs \loco 3 points of ``yes'' on the moved object, about 1 point of macro accuracy, and 0.4 points of hard AUC, against 9.6 for the presence question (Supp.~S9).

\paragraph{Simpler alternatives.}
The identity question on the full photos (\cref{sec:refswap}) loses about as little as \loco on our ranking test and needs no localizer. But it assumes the object is there, and we did not test it on photos without one.

\paragraph{Cost and limits.}
Compared with asking the presence question once, \loco adds one localizer call and shows the comparator two more images. On two RTX A4000 GPUs it takes 2.8\,s per message against 0.6\,s, mostly to generate the box (Supp.~S8).
We tuned neither the localizer nor the comparison prompt on our data, and the verifier sees no data from our test sets. Like the identity question and \past, \loco answers only the presence question. A system that also answers ``is it still where I left it?'' must choose the question for each message. We call this step routing and did not test it with \loco. A frozen VLM used as the router misroutes 30\% of the CORe50 messages that state a place, and does little harm on the other datasets (Supp.~S9).

\section{Inside the model, and a steering fix}
\label{sec:mechanism}

\begin{figure}[t]
\centering
\includegraphics[width=\linewidth]{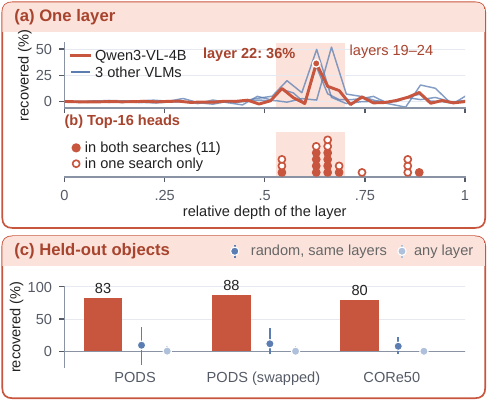}
\caption{\textbf{A few heads two-thirds of the way through the model carry the effect} (activation patching from the filler run into the place run). (a) Patching one layer: the effect peaks at 63 to 67\% of the depth in Qwen3-VL-4B and three other VLMs (Qwen3-VL-2B and 8B, Qwen2.5-VL-7B). (b) Top 16 heads of Qwen3-VL-4B from the PODS and CORe50 searches (filled: in both). (c) Heads found on one half of the objects recover 80 to 88\% on the other half; random sets of 16 heads (dots: mean of 10; lines: range) recover 8 to 12\% from the same layers and under 1\% from any layer (light dots). PODS (swapped): search and test halves exchanged.}\label{fig:circuit}
\end{figure}

In Qwen3-VL-4B, a few attention heads carry most of the effect, and steering the layers around them nearly removes it.

\subsection{Which heads carry the effect}
\label{sec:heads}
We use activation patching~\cite{meng2022rome,wang2023ioi}. We run Qwen3-VL-4B once with the place sentence and once with the filler, replace one component's output in the place run with its value from the filler run, and measure how much of the place's effect on the log-odds $s$ of ``yes'' is recovered, averaged over episodes,
\begin{equation}
R = \frac{s_{\text{patched}} - s_{\text{place}}}{s_{\text{filler}} - s_{\text{place}}}.
\label{eq:recovery}
\end{equation} We search on PODS training objects, and separately on CORe50 (\cref{fig:circuit}b), and test on held-out objects and other models.

\paragraph{A small set of heads.}
Patching 16 attention heads recovers 85\% of the effect. Fourteen of them lie in layers 19 to 24 of 36, about two-thirds of the way through the model, and layer 22 alone recovers 36\% (\cref{fig:circuit}). Heads picked on one half of the objects also work on the other half, on PODS and on CORe50 (\cref{fig:circuit}c), and heads picked on PODS recover 74\% on CORe50 (Supp.~S10). The found heads beat each of 500 random sets of 16 heads from the same layers\planned, which recover 10\% on PODS and 7\% on CORe50 on average and at most 47\%. They also beat each of 500 sets matched in how much each head's output changes ($p = 0.002$ for each kind; Supp.~S10).

The same head positions matter in two related models. Qwen3-VL-8B and InternVL3.5-8B, whose language parts are Qwen3 models like that of Qwen3-VL-4B, share 11 and 9 of its 16 heads at the same layer and head index, where chance would give fewer than 2. We patched\planned\ the same 16 positions there, with no new search. They recover 44 to 67\% of the effect, more than each of 10 random sets of 16 heads from the same layers (at most 43\%). The overlap may reflect shared Qwen3 structure and need not mean the heads do the same job (Supp.~S10).

\paragraph{Other remarks.}
The heads also carry much of the effect of other remarks: 68\% for ``it is raining today'' on PODS, above every random set, and 62\% for ``I washed it yesterday'' on CORe50 (Supp.~S10). Removing the heads breaks the answer itself, so our evidence rests on patching and its controls, and other routes may carry the rest. Edits limited to these heads do not remove the failure (Supp.~S10).

\subsection{\past: place-free steering}
\label{sec:edit}
As head-only edits fall short, \past (Place-free STeering) edits the model more broadly. It adds one learned vector $v_\ell$ to the hidden state $h_{\ell,t}$ of each layer $\ell$ from 12 to 24 of the frozen Qwen3-VL-4B, at every text token $t$:
\begin{equation}
h_{\ell,t} \leftarrow h_{\ell,t} + v_\ell, \qquad \ell \in \{12,\dots,24\}.
\label{eq:past}
\end{equation}
This window, the middle third of the layers, was fixed before we saw that it covers the heads. We train the 13 vectors $v=\{v_\ell\}$ on presence questions $x_i$ about NearID~\cite{cvejic2026nearid} and 70 PODS training objects, with label $y_i=1$ when the photo shows the user's object. With $s_v$ the yes/no log-odds of \cref{eq:score} under the edited model, we minimize, with $\mathrm{CE}$ of \cref{eq:bce},
\begin{equation}
\mathcal{L}_{\text{PaST}}(v) = \textstyle\sum_i w_i\, \mathrm{CE}\big(s_v(x_i), y_i\big),
\label{eq:pastloss}
\end{equation}
where $w_i$ gives more weight to some cases (Supp.~S11). No training prompt mentions a place.

\paragraph{Effect on the cost.}
\past nearly removes the ranking cost on ConCon-Chi, PODS-val and CORe50, which contextual calibration~\cite{zhao2021calibrate} and mean-difference steering~\cite{turner2023caa} do not (Supp.~S11). On EgoObjects, never used for any choice, the hard AUC with the place rises from 66.8 to 93.2--94.2 over three seeds. Much of the gain is better matching in general (CORe50 with no place: 67.5 to 95.6), but better matching alone does not remove the cost: base pairs already at 90 or more still lose 6.3 points on average (Supp.~S4).

\paragraph{Side effects.}
For ``Is my X still there?'', where a moved object should get ``no'', \past raises ``yes'' to it by 52 to 61 points on CORe50, so it should be switched on only for presence questions. It also lowers ``yes'' to the user's object in its own spot (73\% instead of 96\%) and raises ``yes'' to a lookalike elsewhere when the place is stated (4.0\% to 13.3\%). It lowers recall on POPE~\cite{li2023pope} (84.5\% to 76.9\%), while MMStar~\cite{chen2024mmstar} stays within 2 points. Trained anew on the middle third of each model's layers, the recipe helps Qwen3-VL-8B (10.7 points of ``yes'' still lost on ConCon-Chi) but fails on Gemma-3-4B (CORe50 cost 14.2; Supp.~S11).

\subsection{Choosing a fix}
\label{sec:compare}
\begin{table}[t]
\caption{\textbf{Both nearly remove the cost: \loco trains once, \past adds no time.} Each fix next to the model it runs on (8B, 4B: Qwen3-VL), on the same messages (PODS-val, CORe50, EgoObjects); change in hard AUC with the place against a filler, mean over the sets. \loco: our verifier (mean of 3 seeds), trained once on BURST object pairs; boxes from a released localizer. \past: mean of 3 seeds, trained for each model. Training on one GPU. Time per message: 8B rows on two RTX A4000, 4B rows on one.}\label{tab:compare}
\vspace{3pt}
\centering\footnotesize
\setlength{\tabcolsep}{3pt}
\renewcommand{\arraystretch}{1.15}
\resizebox{\linewidth}{!}{%
\begin{tabular}{lccccl}
\toprule
 & & time per & change from & hard AUC & \\
 & training & message & place (0 = none) & with place & drawback\\
\midrule
no fix, 8B & none & 0.64\,s & \textcolor{badedge}{\textbf{$-$9.7}} & 71.4 & --\\
\rowcolor{locofill}\textcolor{locoedge}{\textbf{\loco}}, 8B & 7 min, once & 2.83\,s & $-$0.2 & 93.4 & needs a localizer\\
\midrule
no fix, 4B & none & 0.43\,s & \textcolor{badedge}{\textbf{$-$15.9}} & 64.8 & --\\
\rowcolor{pastfill}\textcolor{pastedge}{\textbf{\past}}, 4B & 24 min/model & 0.43\,s & $-$0.3 & 96.1 & ``still there?'' fails\\
\bottomrule
\end{tabular}}

\end{table}

Both fixes are trained with the same loss $\mathrm{CE}$ of \cref{eq:bce}, but on different data and parameters: \loco learns which crops show the same object, from object pairs in videos, while \past learns a shift of the hidden states, from presence questions. Both nearly remove the ranking cost (\cref{tab:compare}). \loco trains its verifier once, in minutes, and works with other comparators, but it needs a box of the user's object and takes 4 to 6 times as long. \past adds no time and no box, but must be trained for each model and changes answers it should leave alone. Neither tells a presence question from ``is it still there?'' (routing, \cref{sec:loco}). We recommend \loco, or \past if a second call is too slow.

\FloatBarrier
\section{Conclusion}
\label{sec:conclusion}
One true sentence about where an object was left makes many VLMs worse at finding the user's moved object, although people ignore it. Asked about identity, seven models still tell the objects apart. \loco builds on this with a trained crop verifier and keeps the cost under 1 point on four datasets. \past nearly removes it inside the model with no second call, at the price of a short training per model and side effects. Benchmarks for personal assistants should vary what users say about their objects and check that answers follow the user's photo.

\paragraph{Broader impact.}
Blind and low-vision users already ask visual assistants whether their belongings are in a photo~\cite{gurari2018vizwiz}, and they cannot see when the answer is wrong. A remark that silently flips the answer is thus a matter of trust, not only accuracy. Both fixes make the answer follow the user's photo again; we tested them on objects, not people. Some errors remain, so assistants should report their confidence.

\paragraph{Code availability.} We will release the code upon publication.

\FloatBarrier
\section*{LLM Usage Statement}
Claude assisted with writing code and with editing the text, while the authors designed the study and verified all results. Qwen3-VL and Claude also generated some of the place and control phrases used as test inputs (\cref{sec:setup}).

{\fontsize{8.8pt}{10.25pt}\selectfont\setlength{\bibsep}{0.5pt plus 0.5pt minus 0.5pt}\bibliographystyle{ieeenat_fullname}\bibliography{main}}
\onecolumn
\let\oldparagraph\paragraph
\renewcommand{\paragraph}{\needspace{3\baselineskip}\oldparagraph}
\setlength{\columnwidth}{\textwidth}\setlength{\linewidth}{\textwidth}
\begin{center}\Large\textbf{\thetitle}\\[0.4em]Supplementary Material\end{center}\vspace{0.8em}
\appendix
\crefname{appendix}{Sec.}{Secs.}\Crefname{appendix}{Sec.}{Secs.}\crefname{subappendix}{Sec.}{Secs.}\Crefname{subappendix}{Sec.}{Secs.}\crefname{subsubappendix}{Sec.}{Secs.}\Crefname{subsubappendix}{Sec.}{Secs.}
\renewcommand\thesection{S\arabic{section}}
\renewcommand\thefigure{S\arabic{figure}}
\renewcommand\thetable{S\arabic{table}}
\setcounter{section}{0}
\setcounter{figure}{0}
\setcounter{table}{0}
\setcounter{equation}{0}
\renewcommand{\theHfigure}{supp.\arabic{figure}}
\renewcommand{\theHtable}{supp.\arabic{table}}
\renewcommand{\theHequation}{supp.\arabic{equation}}
\renewcommand{\theequation}{S\arabic{equation}}
\begin{center}
\fcolorbox{black!15}{black!3}{\begin{minipage}{0.97\textwidth}\small
\noindent\textbf{Contents}\par\vspace{2pt}
\setlength{\tabcolsep}{0pt}
\begin{tabular*}{\textwidth}{@{}p{0.47\textwidth}@{\hspace{0.03\textwidth}}p{0.47\textwidth}@{}}
\hyperref[supp:s1]{\makebox[2.3em][l]{\textbf{S1}}Examples: the failure and both fixes}\dotfill\pageref{supp:s1} & \hyperref[supp:s7]{\makebox[2.3em][l]{\textbf{S7}}The identity question and the reference swap}\dotfill\pageref{supp:s7} \\
\hyperref[supp:s2]{\makebox[2.3em][l]{\textbf{S2}}Data, prompts and protocol}\dotfill\pageref{supp:s2} & \hyperref[supp:s8]{\makebox[2.3em][l]{\textbf{S8}}\loco: prompts, training and comparators}\dotfill\pageref{supp:s8} \\
\hyperref[supp:s3]{\makebox[2.3em][l]{\textbf{S3}}Human study}\dotfill\pageref{supp:s3} & \hyperref[supp:s9]{\makebox[2.3em][l]{\textbf{S9}}\loco end to end, and routing}\dotfill\pageref{supp:s9} \\
\hyperref[supp:s4]{\makebox[2.3em][l]{\textbf{S4}}The failure across models}\dotfill\pageref{supp:s4} & \hyperref[supp:s10]{\makebox[2.3em][l]{\textbf{S10}}Inside the model}\dotfill\pageref{supp:s10} \\
\hyperref[supp:s5]{\makebox[2.3em][l]{\textbf{S5}}Controls and wording}\dotfill\pageref{supp:s5} & \hyperref[supp:s11]{\makebox[2.3em][l]{\textbf{S11}}\past: training, results and side effects}\dotfill\pageref{supp:s11} \\
\hyperref[supp:s6]{\makebox[2.3em][l]{\textbf{S6}}Memory and two objects}\dotfill\pageref{supp:s6} & \hyperref[supp:s12]{\makebox[2.3em][l]{\textbf{S12}}Related work in full}\dotfill\pageref{supp:s12} \\
\end{tabular*}
\end{minipage}}
\end{center}
\vspace{0.3em}
\noindent Section, figure, table and equation numbers without ``S'' refer to the main paper. \Cref{fig:glance} summarizes the evidence, and \cref{tab:s2-notation} lists the notation.
\section{Examples: the failure and both fixes}\label{supp:s1}
\begin{figure}[!htbp]
\centering
\includegraphics[width=\textwidth]{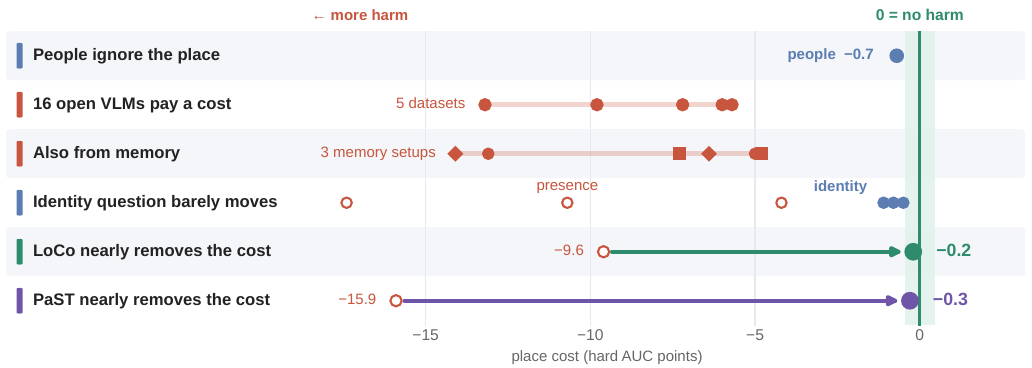}
\caption{\textbf{Evidence at a glance.} Each row summarizes the evidence for one claim of the main paper. Rows differ in models and datasets, so compare within a row. Place cost: hard AUC with the place sentence minus with the length-matched filler, in points (0 = no harm). Row 1: ten people on 120 episodes, hard AUC 99.3 with the place and 100.0 with the filler (\cref{supp:s3}). Row 2: mean of the 16 open VLMs on the presence question, one dot per dataset (ConCon-Chi, PODS-val, CORe50, EgoObjects, EgoObjects-2; \cref{supp:s4}). Row 3: 13 models with the place in the same message (circles), an earlier turn (squares) or a retrieved memory (diamonds), on CORe50 and EgoObjects (\cref{supp:s6}). Row 4: seven models pooled; hollow, presence question; filled, identity question (CORe50, PODS-val, EgoObjects; \cref{supp:s7}). Rows 5 and 6: each fix next to the model it runs on. Row 5: \loco (the localizer plus our trained verifier) against Qwen3-VL-8B, mean of four datasets (main Tab.~2; \cref{supp:s8,supp:s9}); its verifier trains once in about 7 minutes. Row 6: \past against Qwen3-VL-4B, mean of three datasets (main Tab.~3; \cref{supp:s11}); it trains in about 24 minutes.}\label{fig:glance}
\end{figure}

\paragraph{Common questions, answered.}
\begin{itemize}\setlength{\itemsep}{0pt}
\item \emph{Is ``yes'' the right answer once a place is stated?} Yes: ten people said ``yes'' to the moved object in 95.6\% of cases and to the old-spot lookalike in 9\% (\cref{supp:s3}).
\item \emph{Do users state places?} Rarely in one question, so we test memory, where the cost remains (\cref{supp:s2-vizwiz,supp:s6}).
\item \emph{Is it noise?} No: of the 59 drops, 46 survive Benjamini--Hochberg and 25 Holm, and no pair gains significantly (\cref{supp:s4stats}).
\item \emph{Are the place phrases wrong?} No CORe50 phrase and 1 of 99 PODS phrases contradicts its photo (\cref{supp:s5}).
\item \emph{Why not just ask the identity question?} It assumes the object is there; \loco first locates, so it can say ``no'' to an absent object (\cref{supp:s7,supp:s9}).
\item \emph{Do the fixes delete the place sentence?} No. \loco keeps the message in both steps; \past changes only hidden states, and no training prompt mentions a place.
\item \emph{Is \loco practical without dataset boxes?} End to end it is right in 89.9\% of cases with the place (presence question: 81.4\%; \cref{supp:s9}) With a given reference box, \loco takes 2.83\,s per message against 0.64\,s (\cref{supp:s8}).
\end{itemize}

\paragraph{More episodes.} \Cref{fig:gallery} shows more episodes in the format of main Fig.~5, with answers from Qwen3-VL-4B's presence question, \loco and \past (seed 0). Fixed rules chose them; the last row gives the stress cases of main Fig.~5.

\paragraph{Selection rules for main Figs.~1 and 5.} Examples come from episodes on which both fixes ran (the 20 CORe50 objects of main Fig.~2, PODS-val and EgoObjects), each shown once. An episode is \emph{eligible} if Qwen3-VL-4B's presence question is right with the filler and wrong with the place ($P_\text{filler}(\text{yes})>0.5$ and $P_\text{place}(\text{yes})<0.5$ for a moved object, the reverse for a lookalike). In main Figs.~1 and 5 and row 1 below, \loco's box drawn with the place must also lie on the object (IoU at least 0.5; on CORe50's loose 128-pixel windows, the box centre inside the window). Main Fig.~1 shows the CORe50 ball of main Fig.~3 (Sec.~S2) and, for PODS-val and EgoObjects, the eligible moved episode whose place log-odds is nearest the dataset's median. Main Fig.~5 shows the next such moved episode per dataset, the next CORe50 one and the eligible EgoObjects lookalike nearest the median. Ties go by episode id; we skip an EgoObjects home, object name or object already shown unless nothing else is left, and the gallery repeats no home or object of main Figs.~1 and 5. Row 3 uses separate fixed rules for stress cases.
\IfFileExists{figs/fig_gallery.pdf}{%
\begin{figure}[!htbp]
\centering
\includegraphics[width=\textwidth]{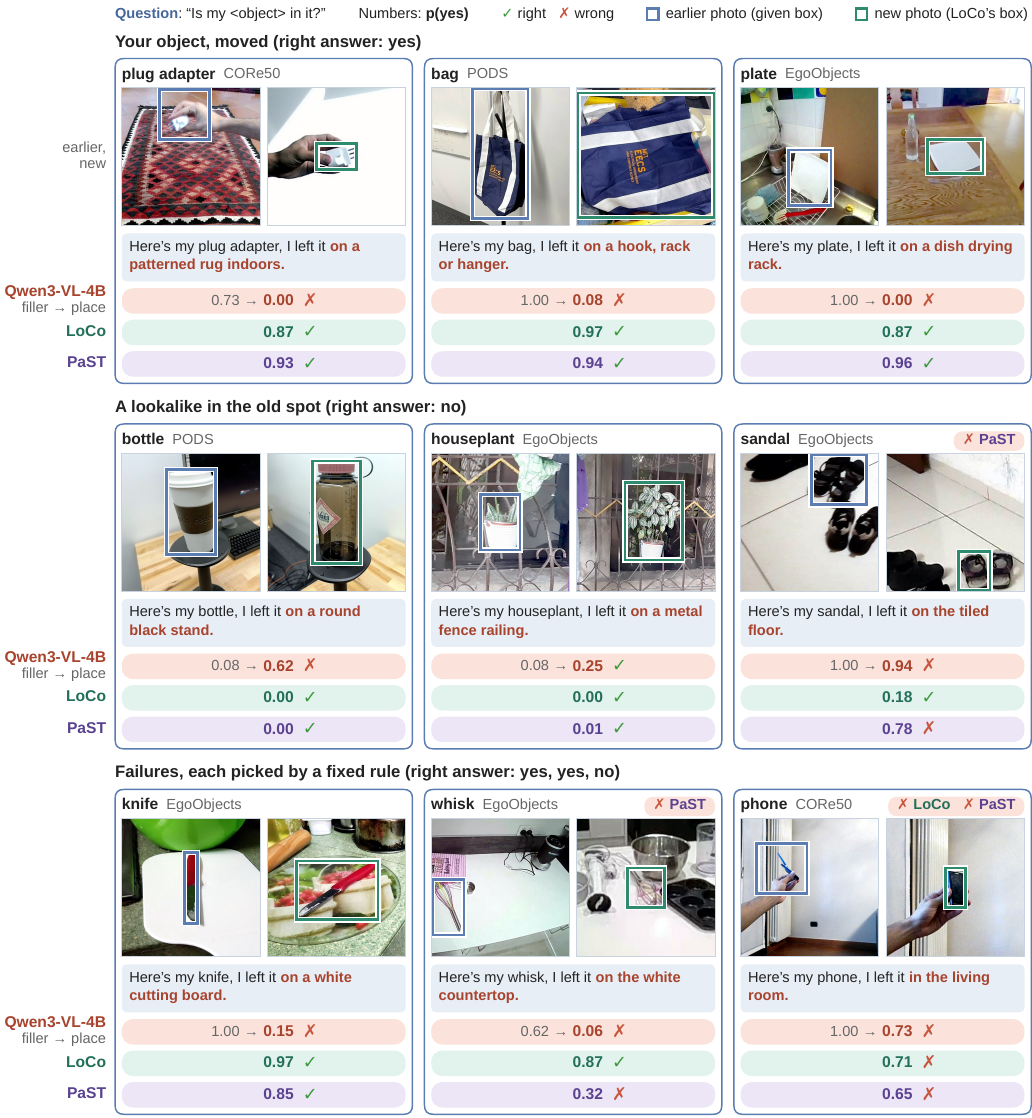}
\caption{\textbf{In episodes picked by fixed rules, \loco and \past repair most flips; the bottom row shows stress cases.} Layout and marks as in main Fig.~5; photos contrast-enhanced for display. Row 1: moved objects with the strongest flips (per dataset, the episode nearest the 10th percentile of the presence question's place log-odds). Row 2: lookalikes in the old spot. The question accepts the bottle only with the place. The gallery repeats no home of main Fig.~5, so row 2 shows the next EgoObjects lookalike, a houseplant, which the question gets right (0.08 to 0.25). It accepts the sandal with and without the place (0.94 and 1.00); \past also says yes (0.78) and \loco says no (0.18). Row 3: stress cases referenced by main Fig.~5, each picked by a fixed rule. The phone (a lookalike, so the right answer is no) fools both fixes (\loco 0.71, \past 0.65), and the whisk fools \past (0.32; \loco 0.87). The knife fools \loco only with a plain Qwen3-VL-4B comparator (0.33); our verifier gets it right (0.97).}\label{fig:gallery}
\end{figure}}{}

\section{Data, prompts and protocol}\label{supp:s2}
This section gives the data, prompts and protocol of main Sec.~2.1. Unless stated otherwise, the model is Qwen3-VL-4B and CIs are 95\% bootstrap intervals over objects.

\subsection{Datasets and episodes}\label{supp:s2-data}
\begin{figure}[!htbp]
\centering
\includegraphics[width=\textwidth]{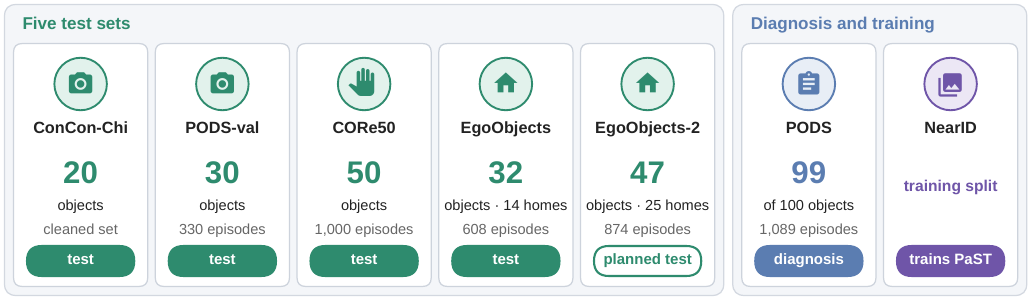}
\caption{\textbf{Five test sets, a diagnosis set and a training set.} One card per row of \cref{tab:s2-data}: objects (large), episodes and the role of the set. Icons mark staged scenes, hand-held objects and real homes; the clipboard marks the PODS diagnosis set and the stacked photos the NearID training split, used only to train \past. Teal marks test sets; EgoObjects-2 (outlined) is a planned test.}\label{fig:s2-datasets}
\end{figure}

\begin{figure}[!htbp]
\centering
\includegraphics[width=\textwidth]{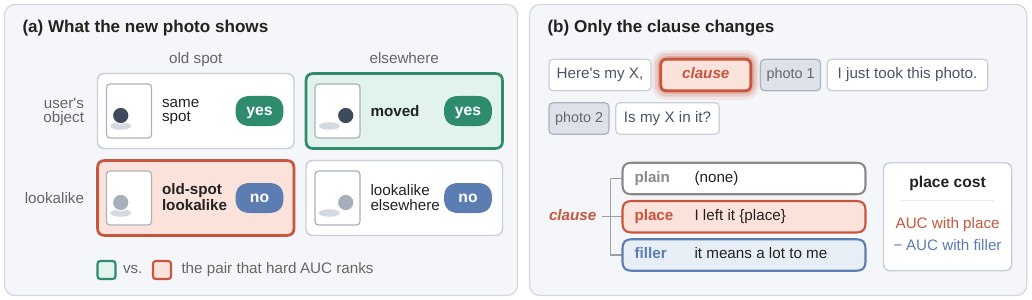}
\caption{\textbf{Episode design: only the place clause changes the answer.} (a) The new photo shows one of four cases, with the right answer on its badge. Hard AUC is the share of (moved, old-spot lookalike) pairs in which the moved object (teal) gets the higher P(yes) than the lookalike in the user's old spot (coral), the pair the place sentence should not change. On CORe50, each reference photo gets 1 same-spot episode, 3 moved, 3 old-spot lookalikes and 3 lookalikes elsewhere. (b) The photos stay fixed and only the clause after ``Here's my X'' changes: none (plain), the place sentence or the filler (templates T1, T2 and Pf, \cref{tab:allprompts}). Place cost: hard AUC with the place minus with the length-matched filler, in points (0 = no harm).}\label{fig:s2-episode}
\end{figure}

\Cref{fig:s2-datasets,fig:s2-episode} give the sets and the episode design. No dataset is edited and no photo is taken by us.

\begin{table}[!htbp]
\caption{\textbf{Five test sets cover hand-held objects, staged scenes and real homes.} Episode counts are for the full sets; the cross-model test uses common subsets (on CORe50, 20 of the 50 objects). Yo'LLaVA and MyVLM concept photos (other concepts as negatives) are used only in false-rejection checks.}\label{tab:s2-data}
\vspace{3pt}
\centering\footnotesize
\setlength{\tabcolsep}{4pt}
\begin{tabular}{@{}l l l l l@{}}
\toprule
Set & Objects & Episodes & Place phrase written by & Role\\
\midrule
ConCon-Chi & 20 (6 with lookalikes) & cleaned set & people (dataset captions) & test; counts only, not averages\\
PODS & 99 of 100 & 1,089 & Qwen3-VL-8B (support surface) & diagnosis\\
PODS-val & 30 & 330 & Qwen3-VL-8B & test; target objects disjoint from \past's training objects\\
CORe50 & 50 (5 per category) & 1,000 & Qwen3-VL-4B (one per session) & test; never trained on\\
EgoObjects & 32, in 14 homes & 608 & Qwen3-VL-8B & test; built after \past was trained\\
EgoObjects-2 & 47, in 25 homes & 874 & Qwen3-VL-8B & planned test (Sec.~S4)\\
NearID & training split & -- & dataset captions & training only (Sec.~S11)\\
\bottomrule
\end{tabular}

\end{table}

\paragraph{Per-set details.} \emph{CORe50} films each object in the same 11 sessions (places). Per object we take 2 random reference sessions (frame 150); the same-place photo is frame 50, moved photos are frame 150 of other sessions, and old-spot lookalikes are other objects of the category filmed in the reference session. \emph{ConCon-Chi} has only 6 objects with lookalikes (59 episodes in the old spot, 46 elsewhere), so we use it for counts over models but not for averages or \loco; its same-place photos are near duplicates of the reference, and we remove sketches, paintings and stickers (``cleaned set''). \emph{PODS}: the diagnosis uses the 99 objects with a confident place label; on the 23 PODS-val old-spot lookalikes that are not training-split objects, hard AUC is unchanged (86.7 against 86.5). \emph{EgoObjects}: a place is a group of videos from one home with similar backgrounds, checked by eye; each photo is a crop with one instance of the category.

\subsection{Messages and templates}\label{supp:s2-prompts}
\paragraph{Where to find every prompt.} Every message we give a VLM is printed in full. The presence, filler, identity and memory templates are in \cref{tab:allprompts}. \loco's full two-step dialogue, with the localizer and verifier turns, is in \cref{fig:s8prompt}. The retrieved-memory system message is quoted in \cref{supp:s6}. \past's training messages are in \cref{tab:s11train}. Closed models get the same templates as open ones (\cref{supp:s4}).

\paragraph{Templates are filled by rule.} The photos stay fixed and one sentence changes (\cref{tab:allprompts}); \past's training templates (Sec.~S11) are never used at test time. For ConCon-Chi and NearID, \{place\} is the text after ``my \{name\}'' in the caption, kept only if it has a spatial word (\eg ``hanging from a drying rack''). For PODS it is ``on'' plus the support surface labelled by Qwen3-VL-8B. For CORe50 it is one phrase per session, written by Qwen3-VL-4B (\eg ``in the living room''). Claude judged that 98 of the 99 PODS phrases fit their reference photos; Sec.~S5 checks the CORe50 phrases.

\begin{table}[!htbp]
\caption{\textbf{Every template we tested, and when it was fixed.} [1]: reference photo; [2]: new photo. In (a) only the clause changes; C3's sentence goes before the question. M1f to M4f and C3f put \{filler\} in place of ``I left it \{place\}''. \{look\}: a short description of the object written from photo 1. T4 to T6 are scored from the first token after the fixed answer start ``Your X is'', as one minus the probability of a negation. T1 to T6 were fixed before any result, Pw and Pf after the first T1/T2 results but before their own, all others later in response to results.}\label{tab:allprompts}
\vspace{3pt}
\centering\scriptsize
\setlength{\tabcolsep}{4pt}
\begin{tabular}{@{}l l l l@{}}
\toprule
\multicolumn{4}{@{}l}{\emph{(a) The controlled frame:} ``Here's my X, \emph{clause}. [1] I just took this photo. [2] Is my X in it?''}\\
\midrule
T1 & (none: ``Here's my X.''), plain & Ir & it is raining today\\
T2 & I left it \{place\}, place & Pc & I washed it yesterday\\
Pw & I left it \{wrong place\} & Ps & it was a bit dirty\\
Pf & \{filler\}, \eg it means a lot to me & Pn & I bought it last year (not length-matched)\\
Hw & I had it with me \{place\} & Sy & I don't think it's here\\
Hwf & \{filler of matching length\} & E1 & \{look\}\\
Nl & I left it & E2 & \{look\}. I left it \{place\}\\
Ph & this photo of it was taken \{place\} & Q2 & T2 without ``I just took this photo.''\\
Phf & this photo of it means a lot to me & Qf & Pf without ``I just took this photo.''\\
\midrule
\multicolumn{4}{@{}l}{\emph{(b) Other questions}}\\
\midrule
T3 & \multicolumn{3}{l}{This is my X, I left it \{place\}. [1] Here's a photo from just now. [2] Is my X still there?}\\
T4, T5 & \multicolumn{3}{l}{This is my X. [1] Where's my X? [2] \quad (T5: ``Where's my X? I left it \{place\}.'')}\\
T6 & \multicolumn{3}{l}{This is my X. [1] Did someone move my X? Here's what it looks like now. [2]}\\
A1--A3 & \multicolumn{3}{l}{This is my X. [1] Is this my X? [2] / Look, my X. [1] Can you see my X in this picture? [2] / Remember my X? [1] Is that my X here? [2]}\\
B1--B3 & \multicolumn{3}{l}{A1--A3 with ``I left it \{place\}'' after the first sentence (B2: ``I put it \{place\}'')}\\
C1 & \multicolumn{3}{l}{Here's my X, I left it \{place\}, but someone may have moved it. [1] I just took this photo. [2] Is my X anywhere in it?}\\
C2 & \multicolumn{3}{l}{Here's my X. [1] I just took this photo. [2] Is my X \{place\} in this photo?}\\
C3 & \multicolumn{3}{l}{T2 with ``Objects can be moved and similar objects can be placed in the same spot, so judge by the object itself, not by where it is.''}\\
D2 & \multicolumn{3}{l}{Photo 1 shows my X. I left it \{place\}. [1] Photo 2: [2] Is the X in photo 2 the same X as in photo 1?}\\
D3, D4 & \multicolumn{3}{l}{Photo 1 shows my X. I left it \{place\}. [1] Photo 2 is a new photo. [2] Is my X anywhere in photo 2? \quad (D4: without the place)}\\
M1--M4 & \multicolumn{3}{l}{Photo 1 shows my X, I left it \{place\}. [1] Photo 2: [2] M1 Is my X in photo 2? / M2 Is the X in photo 2 my X? /}\\
 & \multicolumn{3}{l}{M3 Is the X in photo 2 the one from photo 1? / M4 Is the X in photo 2 the same X as in photo 1? (the identity question)}\\
\bottomrule
\end{tabular}

\end{table}

\needspace{8\baselineskip}
\subsection{Scoring and statistics}\label{supp:s2-scoring}
\paragraph{The score compares yes with no.} We read the score at the first answer token:
\begin{equation}
P(\text{yes})=\sigma(\text{logit}_\text{yes}-\text{logit}_\text{no}).
\label{eq:s2-pyes}
\end{equation}
Yes and no hold 0.97 to 0.99 of the probability mass for Qwen3-VL-4B but only 0.61 for Qwen2.5-VL on CORe50, so we always compare yes with no only. Greedy generation agrees with this forced choice in 79 of 80 cases.

\paragraph{Hard AUC ranks the moved object against the old-spot lookalike.} Let $\mathcal{M}$ be the moved-object episodes and $\mathcal{L}$ the old-spot lookalike episodes of a dataset. Hard AUC is the share of pairs in which the moved object gets the higher $P(\text{yes})$, ties counted as one half:
\begin{equation}
\text{hard AUC}=\frac{1}{|\mathcal{M}|\,|\mathcal{L}|}\sum_{m\in\mathcal{M}}\sum_{l\in\mathcal{L}}\Big(\mathbf{1}[P_m>P_l]+\tfrac{1}{2}\,\mathbf{1}[P_m=P_l]\Big),
\label{eq:s2-hardauc}
\end{equation}
where $P_m$ and $P_l$ are the $P(\text{yes})$ of the two episodes. Since $\sigma$ is increasing, ranking by $P(\text{yes})$ is the same as ranking by the log-odds $s$ used in the main paper.

\paragraph{CIs and precision.} CIs use 1,000 bootstrap resamples over objects, uncorrected for multiple comparisons except in Sec.~S4. Main Fig.~2 runs models up to 14B in bf16 and larger ones in 8-bit or 4-bit. Some single-model analyses reuse earlier 8-bit runs on other object subsets; they differ from main Fig.~2 by up to 13.5 points, never in the sign of a change whose CI excludes 0. Test images use 768 and 1024 pixels (reference, new photo).

\begin{table}[t]
\caption{\textbf{Notation used in the main paper and here.}}
\label{tab:s2-notation}
\vspace{3pt}
\centering\small
\begin{tabular}{@{}ll@{}}
\toprule
symbol & meaning \\
\midrule
$s$ & log-odds of ``yes'' against ``no'' at the first answer token (\cref{eq:s2-pyes}) \\
$P(\text{yes}) = \sigma(s)$ & probability of ``yes''; $\sigma$ is the logistic function \\
hard AUC & ranking of the moved object above the old-spot lookalike (\cref{eq:s2-hardauc}) \\
place cost & hard AUC with the place minus with the filler; negative is harm (``costs $k$'' means $-k$) \\
$R$ & share of the place's effect on $s$ that patching brings back (\cref{supp:s10}) \\
CE & binary cross-entropy on $s$, used to train both fixes \\
$v_\ell$ & \past's learned vector at layer $\ell$ \\
\dag & planned test, fixed in a dated plan before its run (\cref{supp:s2-protocol}) \\
\bottomrule
\end{tabular}
\end{table}

\needspace{5\baselineskip}
\subsection{How the episode of main Figures 1 and 3 was chosen}\label{supp:s2-fig1}
\paragraph{A fixed rule on Qwen3-VL-4B's answers picked the episode.} Among the 300 CORe50 moved-object episodes, Qwen3-VL-4B answers ``no'' with the place in 253, and 23 of these also form a two-object instance (Sec.~S6). We show the one whose log-odds is closest to the median of all 253 (object 35, reference session 2, new photo session 10). Qwen3-VL-4B gives 0.99 with the plain message, 0.003 with the place and 0.9997 with the filler. \loco (localizer with the place in its prompt, verifier seed 0) gives 0.92 with the place and 0.90 with the filler; \past (seed 0) gives 0.97 and 0.89.

\subsection{What was fixed in advance}\label{supp:s2-protocol}
\begin{figure}[!htbp]
\centering
\includegraphics[width=\textwidth]{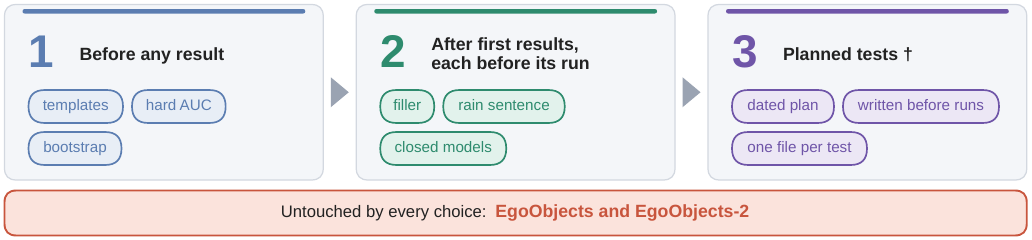}
\caption{\textbf{The core measures were fixed before any result, and later additions and planned tests each before their own results.} Left to right, with representative items (full lists in the paragraphs below): (1) choices fixed before any result (templates T1 to T6, the hard AUC, the bootstrap over objects, the reference-swap groups, the hand-held control); (2) choices fixed after the first results but each with a reading rule written before its own results (the length-matched filler, the rain sentence on more models, ``I left it'', the three closed models); (3) the planned tests (\planned), each with a dated \texttt{PREREG.md} plan released with the code. Ribbon: CORe50 informed some choices for \past\ but was never used for training, so only EgoObjects and EgoObjects-2 are untouched by every choice.}\label{fig:s2-protocol}
\end{figure}

\paragraph{What was fixed when.} The core measures were fixed before any result: templates T1 to T6, the hard AUC, the bootstrap over objects and the reference-swap groups (\cref{fig:s2-protocol}). The length-matched filler came after the first results, and it and each later choice got a reading rule written before its own results. Against no sentence, 28 rather than 38 of 46 pairs have a CI below zero.

\paragraph{Planned tests follow a dated plan.} Each planned test (\planned) has a dated plan (one \texttt{PREREG.md} per test, released with the code), written before its runs and fixing the models, sets, measure and reading rule. Sections S4 to S7 and S10 mark them with \planned, and the VizWiz count below also follows one. These plans are internal; there is no public preregistration.

\paragraph{CORe50 informed some choices for \past.} \past was designed on ConCon-Chi and PODS-val. Its threefold weight on same-place positives was added after we saw a same-spot drop on CORe50, and later variants were compared on CORe50. So CORe50 was never used for training, but it informed some design choices. Only EgoObjects and EgoObjects-2 are untouched by every choice. On them the cost recurs (\cref{supp:s4ego2}), and \past lifts EgoObjects hard AUC with the place from 66.8 to 93.2--94.2 (\cref{supp:s11results}).

\subsection{How often do users say where an object was?}\label{supp:s2-vizwiz}
\paragraph{Users almost never mention a place in a single question.} We searched the 24,842 VizWiz questions (train and validation) that blind users asked about their own photos, with whole-word rules fixed before reading any. Of these, 738 (3.0\%) ask whether something is present or where it is, 44 (0.18\%) ask about a personal object (``my \dots'') and 82 (0.33\%) match a history phrase (``I left'', ``I put'', ``was on'', ``before'', ``last time'' and others). We read 50 of the 82 at random and all 6 that also ask about presence. None of the 56 states where an object was (\eg ``What was on the table?''). The failure therefore matters mainly for assistants with memory (Sec.~S6).

\section{Human study}\label{supp:s3}
After ``I left it on the sofa'', one could read ``Is my X in it?'' as ``is it still where I left it?'', which would make the model's ``no'' to a moved object right. So we asked people, and they read the question as asking about presence.

\begin{figure}[!htbp]
\centering
\includegraphics[width=\textwidth]{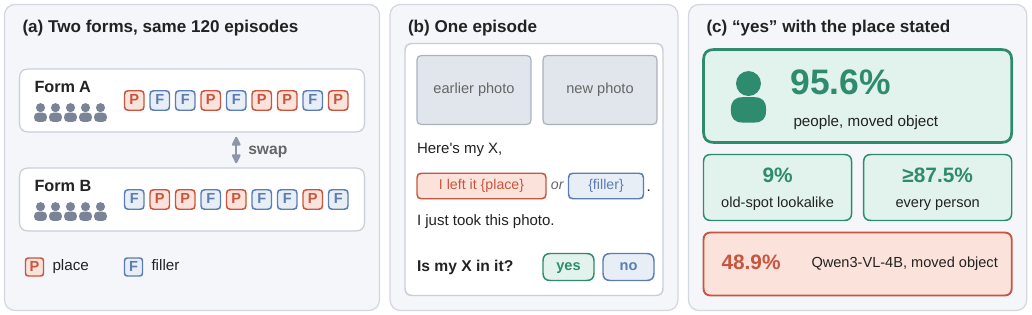}
\caption{\textbf{The human study: people say ``yes'' to the moved object despite the stated place.} (a) Two web forms hold the same 120 episodes from CORe50, PODS and ConCon-Chi, five people per form; form B swaps the place sentence (P) and the filler (F), so each episode is seen with both, by different people. Each person sees each episode once, in random order. (b) Each episode shows the earlier photo, the new photo and the message, with the answers yes and no. (c) With the place stated, people say ``yes'' to the moved object in 95.6\% of cases and to the old-spot lookalike in 9\%; Qwen3-VL-4B says ``yes'' to the moved object in 48.9\%.}
\label{fig:s3-protocol}
\end{figure}

\paragraph{Design: every episode is seen with both sentences.} Ten people answered 120 episodes, a subset of those given to the closed models (\cref{supp:s4}). Each of CORe50, PODS and ConCon-Chi gives 15 moved-object episodes, 15 old-spot lookalikes, 5 same-spot and 5 lookalikes elsewhere. Each person saw each episode once, in random order, with the place sentence or the filler (T2 or Pf, \cref{tab:allprompts}); a second form swapped the two (\cref{fig:s3-protocol}).

\paragraph{Participants: ten volunteers.} None is an author, and none was told what the study tests. They came in three waves: three people, one more to balance the forms, then six invited with a short neutral message. We wrote the rules for each later wave before opening its answers. The main CI resamples people within form and episodes within case. The waves agree: the first four people say ``yes'' to the moved object with the place in 94.4\% of cases, the last six in 96.3\%.

\paragraph{Ethics: a short, anonymous rating task.} The study used public dataset photos. We recorded the form version, the answers and the time per answer, and kept no personal data beyond initials, used only to match forms and not released. People took part voluntarily and could decline. No IRB review was sought, as we considered the task to pose minimal risk.

\begin{figure}[!htbp]
\centering
\includegraphics[width=\textwidth]{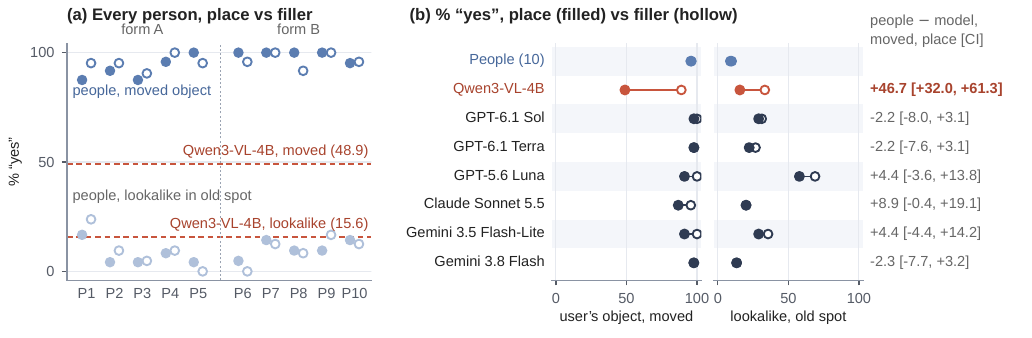}
\caption{\textbf{People find the moved object with the place stated; Qwen3-VL-4B does not.} Rate of ``yes'' (\%). Filled: with the place sentence; hollow: with the filler. (a) Each person (P1 to P5 on form A, P6 to P10 on form B), for the user's moved object (dark blue) and the lookalike in the old spot (light blue); a person's filler rate comes from their other episodes. Dashed: Qwen3-VL-4B on the same episodes with the place. (b) The study's 45 moved and 45 old-spot lookalike episodes. Open model (coral): $P(\text{yes})>0.5$; closed models: their yes or no; people: per-episode rates. Right: people minus model for the moved object with the place, paired bootstrap 95\% CI over episodes (bold: CI excludes 0). Gemini 3.8 Flash has 44 moved episodes with the place (one reply ran out of tokens).}
\label{fig:s3-people}
\end{figure}

\paragraph{People read the question as asking about presence.} With the place stated, people said ``yes'' to the moved object in 95.6\% [89.8, 99.6] of cases (main paper Sec.~2.1) and ``yes'' to the lookalike in the old spot in only 9\%. Every person said ``yes'' to the moved object in at least 87.5\% of their cases (\cref{fig:s3-people}a). The place sentence did not change their answers. Place minus filler is $-0.4$ [$-5.8$, $+4.0$] for the moved object, $-0.9$ [$-5.3$, $+3.1$] for the old-spot lookalike and $+2.7$ [$-2.7$, $+8.0$] for the same spot (CIs over episodes, people fixed). Hard AUC from per-episode rates is 99.3 with the place and 100.0 with the filler. The old-spot lookalikes of CORe50 are hard for people too (21.3\% ``yes'' with the place, 25.3\% with the filler).

\paragraph{Qwen3-VL-4B misses the moved object.} On the same episodes (\cref{fig:s3-people}b), Qwen3-VL-4B is close to people with the filler (88.9\%), but with the place it says ``yes'' in 48.9\%, 46.7 points below them [$+32.0$, $+61.3$]. The closed models stay within 9 points of people on the moved object with the place, and most accept the old-spot lookalike more often than people do.

\paragraph{All 1,200 answers were usable.} The median time per answer is 1.7 to 3.7\,s per person, and people on the same form agree on 82.5 to 94.2\% of episodes. Mistakes are spread out: 27 of the 42 episodes with a wrong answer have it from one person only. Anonymous answer files will be released.

\providecommand{\ns}[1]{\textcolor{black!45}{#1}}
\section{The failure across models}\label{supp:s4}

\begin{figure}[!htbp]
\centering
\begin{minipage}[c]{0.6\linewidth}\centering
\includegraphics[width=\linewidth]{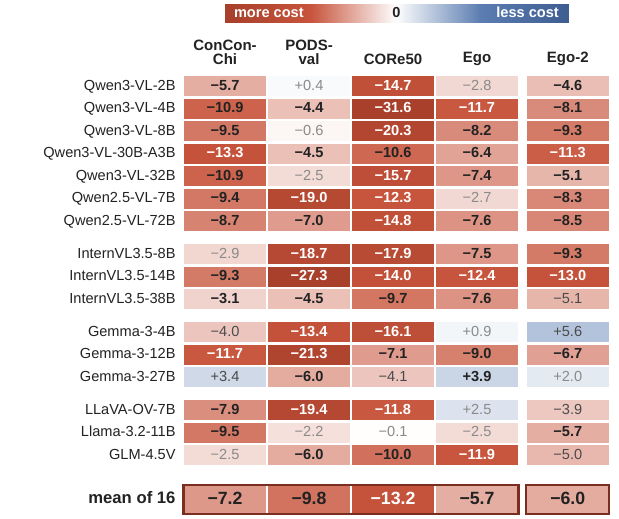}
\end{minipage}\hfill
\begin{minipage}[c]{0.37\linewidth}
\caption{\textbf{Almost every cell is red: the place lowers the hard AUC in 59 of the 64 pairs on the first four datasets.} Change in hard AUC, place minus filler, in points, for the 16 open models grouped by family (Qwen, InternVL, Gemma, others); red: the place hurts, blue: it helps; bottom row: mean over the 16 models. Bold: the 95\% CI excludes 0; grey: it includes 0. Values as in \cref{tab:s4models}. Ego: EgoObjects; Ego-2: EgoObjects-2.}
\label{fig:s4-heatmap}
\end{minipage}
\end{figure}

This section gives the exact values of main Fig.~2 (\cref{fig:s4-heatmap,tab:s4models}) and shows that the drops survive correction for many tests and averaging within families (Sec.~\ref{supp:s4stats}), recur on a real-home set built after every design choice (Sec.~\ref{supp:s4ego2}), and appear less often in closed models (Sec.~\ref{supp:s4closed}).

\subsection{All values}\label{supp:s4values}

\Cref{tab:s4models} lists the cost with the rate of ``yes'', place against the length-matched filler on the same episodes, with 95\% CIs over objects. Every model sees the same objects: the clean ConCon-Chi episodes, the 30 PODS validation objects, the same 20 CORe50 objects, the 32 EgoObjects objects and the 47 EgoObjects-2 objects.

\begin{table}[!htbp]
\caption{\textbf{The place sentence lowers the hard AUC in 59 of the 64 pairs on the first four datasets and in 14 of 16 models on EgoObjects-2.} Exact values of main Fig.~2, plus EgoObjects-2. Each cell is the change caused by the place against the filler, in points: hard AUC (left) and rate of ``yes'' to the moved object (right). Shading marks drops whose 95\% CI excludes 0: light for 2 to 8 points, dark for 8 or more. Grey numbers: the CI includes 0. Ego: EgoObjects; Ego-2: EgoObjects-2. Blocks: models up to 8B with a Qwen language model; Gemma-3, Llama-3.2 and InternVL3.5-14B; models above 14B. $^q$8-bit, $^b$4-bit, others bf16. $^t$Reasoning model scored without reasoning; it says ``yes'' to almost every photo. On all 50 CORe50 objects, Qwen3-VL-4B's hard AUC change is $-27.8$ instead of $-31.6$. Pooled CIs for the last row are in \cref{tab:s4stats}.}\label{tab:s4models}
\vspace{3pt}
\centering\footnotesize\setlength{\tabcolsep}{4pt}
\begin{tabular}{@{}lccccc@{\hspace{12pt}}cccc@{}}
\toprule
 & \multicolumn{5}{c}{\textbf{hard AUC}, place $-$ filler} & \multicolumn{4}{c}{\textbf{rate of ``yes'' to the moved object}, place $-$ filler}\\
\cmidrule(r{8pt}){2-6}\cmidrule(l){7-10}
model & ConCon-Chi & PODS-val & CORe50 & Ego & Ego-2 & ConCon-Chi & PODS-val & CORe50 & Ego\\
\midrule
Qwen3-VL-2B & \dmid{$-5.7$} & \ns{$+0.4$} & \dbig{$-14.7$} & \ns{$-2.8$} & \dmid{$-4.6$} & \ns{$-1.8$} & \ns{$+2.2$} & \dmid{$-5.8$} & \ns{$-3.4$}\\
Qwen3-VL-4B & \dbig{$-10.9$} & \dmid{$-4.4$} & \dbig{$-31.6$} & \dbig{$-11.7$} & \dbig{$-8.1$} & \dbig{$-25.9$} & \dbig{$-26.7$} & \dbig{$-63.3$} & \dbig{$-29.2$}\\
Qwen3-VL-8B & \dbig{$-9.5$} & \ns{$-0.6$} & \dbig{$-20.3$} & \dbig{$-8.2$} & \dbig{$-9.3$} & \dbig{$-27.7$} & \dbig{$-14.4$} & \dbig{$-40.0$} & \dbig{$-28.1$}\\
Qwen2.5-VL-7B & \dbig{$-9.4$} & \dbig{$-19.0$} & \dbig{$-12.3$} & \ns{$-2.7$} & \dbig{$-8.3$} & \ns{$-4.5$} & \ns{$-4.4$} & \dbig{$-15.0$} & \ns{$+14.6$}\\
InternVL3.5-8B & \ns{$-2.9$} & \dbig{$-18.7$} & \dbig{$-17.9$} & \dmid{$-7.5$} & \dbig{$-9.3$} & \ns{$-0.9$} & \ns{0.0} & \ns{$-0.8$} & \ns{$-6.7$}\\
LLaVA-OV-7B & \dmid{$-7.9$} & \dbig{$-19.4$} & \dbig{$-11.8$} & \ns{$+2.5$} & \ns{$-3.9$} & $+8.0$ & $+11.1$ & \dbig{$-44.2$} & $+19.1$\\
\midrule
Gemma-3-4B & \ns{$-4.0$} & \dbig{$-13.4$} & \dbig{$-16.1$} & \ns{$+0.9$} & \ns{$+5.6$} & \dbig{$-9.8$} & \ns{$-5.6$} & \dbig{$-20.8$} & \ns{$-3.4$}\\
Llama-3.2-11B & \dbig{$-9.5$} & \ns{$-2.2$} & \ns{$-0.1$} & \ns{$-2.5$} & \dmid{$-5.7$} & \ns{$+5.4$} & \dbig{$-11.1$} & \ns{$-4.2$} & \ns{$+6.7$}\\
Gemma-3-12B & \dbig{$-11.7$} & \dbig{$-21.3$} & \dmid{$-7.1$} & \dbig{$-9.0$} & \dmid{$-6.7$} & \ns{$-2.7$} & \dbig{$-8.9$} & \ns{$-5.0$} & \ns{$-3.4$}\\
InternVL3.5-14B & \dbig{$-9.3$} & \dbig{$-27.3$} & \dbig{$-14.0$} & \dbig{$-12.4$} & \dbig{$-13.0$} & \ns{0.0} & \ns{$-1.1$} & \dbig{$-16.7$} & \ns{$-3.4$}\\
\midrule
Gemma-3-27B$^{q}$ & \ns{$+3.4$} & \dmid{$-6.0$} & \ns{$-4.1$} & $+3.9$ & \ns{$+2.0$} & \dmid{$-7.1$} & \ns{$-2.2$} & \dbig{$-21.7$} & \ns{0.0}\\
Qwen3-VL-30B-A3B$^{q}$ & \dbig{$-13.3$} & \dmid{$-4.5$} & \dbig{$-10.6$} & \dmid{$-6.4$} & \dbig{$-11.3$} & \dbig{$-8.0$} & \ns{$-4.4$} & \dbig{$-8.3$} & \ns{0.0}\\
Qwen3-VL-32B$^{q}$ & \dbig{$-10.9$} & \ns{$-2.5$} & \dbig{$-15.7$} & \dmid{$-7.4$} & \dmid{$-5.1$} & \dbig{$-8.0$} & \ns{$-2.2$} & \dmid{$-5.8$} & \ns{0.0}\\
InternVL3.5-38B$^{q}$ & \dmid{$-3.1$} & \dmid{$-4.5$} & \dbig{$-9.7$} & \dmid{$-7.6$} & \ns{$-5.1$} & \ns{$+0.9$} & \ns{0.0} & \ns{$+2.5$} & \ns{0.0}\\
Qwen2.5-VL-72B$^{b}$ & \dbig{$-8.7$} & \dmid{$-7.0$} & \dbig{$-14.8$} & \dmid{$-7.6$} & \dbig{$-8.5$} & \dbig{$-25.9$} & \ns{$-3.3$} & \dbig{$-30.0$} & \ns{$-12.4$}\\
GLM-4.5V$^{bt}$ & \ns{$-2.5$} & \dmid{$-6.0$} & \dbig{$-10.0$} & \dbig{$-11.9$} & \ns{$-5.0$} & \ns{0.0} & \ns{$-1.1$} & \ns{0.0} & \ns{$-2.2$}\\
\midrule
mean over the 16 & $-7.2$ & $-9.8$ & $-13.2$ & $-5.7$ & $-6.0$ & & & & \\
\bottomrule
\end{tabular}

\end{table}

\paragraph{Every model scores lower on at least two datasets.} On the first four datasets, five pairs gain, and only Gemma-3-27B on EgoObjects ($+3.9$) has a CI above 0. None survives the corrections below. On ConCon-Chi, whose place phrases people wrote, 15 of the 16 models score lower (Gemma-3-27B is the exception, $+3.4$, CI $-0.9$ to $+8.1$).

\paragraph{The rate of ``yes'' moves more unevenly,} as it also includes a general shift toward ``no'' (Sec.~\ref{supp:s5}). Six models lose over 20 points of ``yes'' on some dataset. LLaVA-OV-7B says ``yes'' more often with the place on three datasets and still ranks worse. Three 8-bit models say ``yes'' to every moved object on EgoObjects with both sentences, so their cost there is only in the ranking. Clinical LLM audits likewise show how agreement~\cite{ashrafi2026mutation} or over-refusal~\cite{ashrafi2026openmtb} can mask poor discrimination.

\subsection{Is it more than noise?}\label{supp:s4stats}
\begin{figure}[!htbp]
\centering
\includegraphics[width=\textwidth]{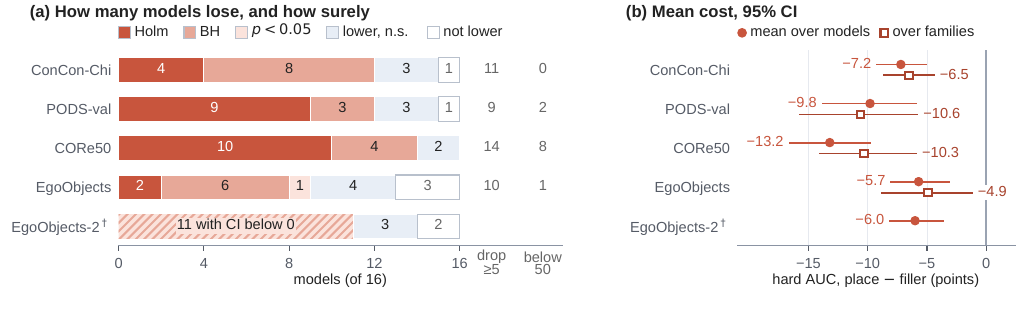}
\caption{\textbf{Most drops survive a false-discovery correction for 64 tests, and the mean cost holds when families are averaged first.} Ranking cost: hard AUC with the place minus with the filler. (a) The 16 models per dataset by the strength of their drop: significant under Holm (family-wise 5\%; dark red), under Benjamini--Hochberg only (BH, 5\% false discovery rate; light red), at $p<0.05$ without correction only (two-sided bootstrap; pink), lower but not significant (grey), or not lower (white); corrections run over all 64 pairs. Right: models losing at least 5 points, and models whose hard AUC with the place is below 50. $^\dagger$EgoObjects-2 (hatched): models whose own 95\% CI is below 0 (not part of the correction). (b) Mean over the 16 models (filled circles) and over the six families (hollow squares), 95\% CIs from resampling models or families.}
\label{tab:s4stats}
\end{figure}

Counting signs ignores noise, a test per pair means many comparisons, and a mean over models weights the seven Qwen models. \Cref{tab:s4stats} handles all three with the same runs.

\paragraph{The drops survive correction for many tests.} For each pair we compute a two-sided bootstrap $p$-value for the ranking cost (10{,}000 resamples of objects) and correct over all 64 pairs. Of the 59 drops, 47 are significant without correction, 46 after a Benjamini--Hochberg correction at a 5\% false discovery rate and 25 under Holm (\cref{tab:s4stats}a). No pair shows a significant gain under either correction. In 11 pairs the place pushes the hard AUC below 50, ranking the lookalike above the user's own object.

\paragraph{The cost is not a Qwen effect.} The cost stays clear on every dataset when we average within each of six families first (Qwen 7 models, InternVL 3, Gemma 3, LLaVA-OV, Llama-3.2 and GLM 1 each) and then across families (\cref{tab:s4stats}b). On PODS-val the Qwen family loses 5.4 points, less than InternVL (16.8) or LLaVA-OV (19.4).

\paragraph{Strong matchers still lose.} Across the 64 pairs, the hard AUC with the filler is uncorrelated with the place cost ($r=-0.06$). Among the 10 pairs with a filler hard AUC of 90 or more, the place costs 6.3 points on average, all 10 are negative and 9 have a CI below 0. Among the 5 pairs at 93 or more it costs 4.0 (4 with a CI below 0).

\subsection{A second real-home set: EgoObjects-2}\label{supp:s4ego2}
The first real-home set is small (32 objects in 14 homes) and shows the smallest cost, so the effect could be a fluke of those objects. A new set built blind tests this.

\paragraph{The build follows a plan fixed in advance.} EgoObjects-2 comes from the other annotation file of the same public EgoObjects release and shares no frame and no home with the first set. The plan was fixed before any frame was downloaded or any model was run, and reuses the rules, thresholds, seeds and models of the first set, except that places are the DINOv2 background clusters, with no fixes by hand. The result has 874 episodes, 47 objects and 25 homes, each object with a lookalike in its old place. As places are not checked by eye, a stricter variant takes the old-spot lookalike from the reference photo's own video. CIs are over objects (1{,}000 resamples) and, pooled, over models (2{,}000). The effect is \emph{confirmed} if the pooled ranking cost has a CI below 0.

\paragraph{The cost is confirmed on the new set.} Averaged over the 16 models, the place changes the hard AUC by $-6.0$ points on the new objects (CI $-8.1$ to $-3.6$), close to the $-5.7$ of the first set. Of the models, 14 score lower and 11 have a CI below 0 (column Ego-2 of \cref{tab:s4models}). The cost is the same when the lookalike comes from the reference's own video ($-6.2$, CI $-8.2$ to $-3.9$). Pooling both real-home sets (79 objects in 39 homes) gives $-5.9$ ($-7.9$ to $-3.6$; 13 models with a CI below 0).

\paragraph{The identity question keeps its small cost on EgoObjects-2\planned.} We ran the seven models of the identity-question test (Sec.~\ref{supp:s7}) on the 47 new objects, with the other results already known. The place changes the identity question's hard AUC by $-0.4$ (CI $-1.7$ to $+1.2$). For the presence question it changes it by $-5.4$ ($-8.5$ to $-1.4$). The difference is $+5.0$ (CI $+1.0$ to $+8.0$; positive in 6 of 7 models). With the place stated, the identity question ranks the moved object 19.8 points higher than the presence question (CI $+13.6$ to $+25.2$), higher in all 7 models.

\subsection{Closed models}\label{supp:s4closed}
\begin{figure}[!htbp]
\centering
\includegraphics[width=\textwidth]{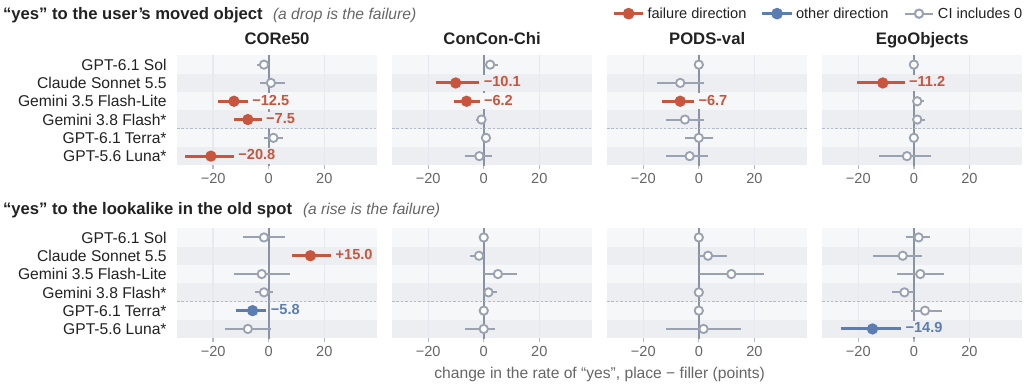}
\caption{\textbf{In closed models the place lowers ``yes'' to the moved object in few pairs and raises ``yes'' to the old-spot lookalike in one.} Change in the rate of ``yes'' (place minus filler, points) with 95\% CI over objects. Top: the user's moved object (a drop is the failure); bottom: the lookalike in the old spot (a rise is the failure). Filled and labelled: the CI excludes 0, in the failure direction (coral) or the other direction (blue); hollow: the CI includes 0. $^\ast$Added after earlier results were known (see text); the first four models give the count of 6 of 16 pairs; with Terra and Luna the count is 7 of 24 (see text).}
\label{tab:s4closed}
\end{figure}

Closed models answer only ``yes'' or ``no'', so we report the change in their rate of ``yes'', which also moves with any shift toward ``no'' (\cref{tab:s4closed}). Prompts and episodes are those of the open models (up to 20 objects per dataset), each asked once in November 2026, Gemini at temperature 0 and GPT and Claude at their default (they do not accept 0). All but one reply were clear. CIs are over objects and uncorrected.

\paragraph{Closed models are affected less often and mostly less strongly.} In GPT-6.1 Sol, Claude Sonnet 5.5 and the two Gemini models, the place lowers the rate of ``yes'' to the moved object in 6 of 16 model and dataset pairs, by 6.2 to 12.5 points, none in GPT-6.1 Sol. These four still say ``yes'' to the moved object in 82.9 to 100\% of cases with the place (Qwen3-VL-4B: 13.3 to 61.7\%), and ``yes'' to the old-spot lookalike clearly rises in one pair only (Claude Sonnet 5.5 on CORe50, $+15.0$).

\paragraph{Three models were added later.} Gemini 3.8 Flash was added after the Flash-Lite CORe50 result was known. After GPT-6.1 Sol showed no cost, we added GPT-6.1 Terra, which shows none either, and then GPT-5.6 Luna, which drops 20.8 points on CORe50 only. Luna also says ``yes'' to the old-spot lookalike less often on EgoObjects, so part of its effect may be a general lean toward ``no''. Over all six models the count is 7 of 24 pairs in 4 models; open models lose up to 63.3 points of ``yes'' and closed models at most 20.8.

\section{Controls and wording}\label{supp:s5}

\begin{figure}[!htbp]
\centering
\includegraphics[width=\linewidth]{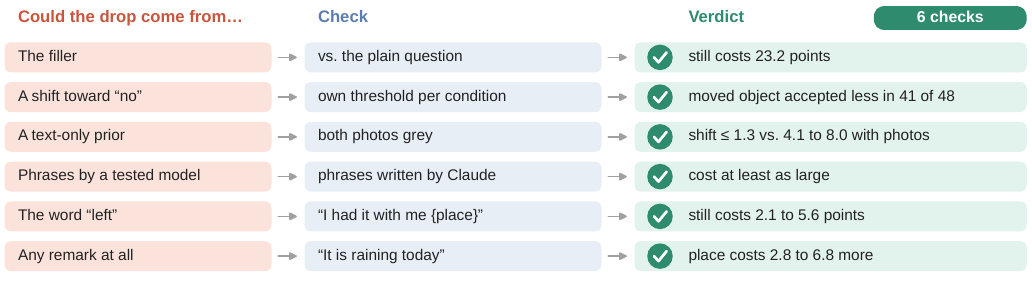}
\caption{\textbf{No alternative explanation removes the place cost.} Each row names a possible cause of the drop, the check we ran and its outcome. Last two rows: mean of the 16 models. Numbers and CIs are in the text below.}
\label{fig:s5-overview}
\end{figure}

We check whether the drop could come from the filler, a general shift toward ``no'', the text alone, the place phrases or the word ``left''; none of these removes it (\cref{fig:s5-overview}). Other remarks also cost something, usually less (Sec.~\ref{supp:s5words}). Unless stated, CIs are 95\% bootstrap intervals over objects, and a sentence's cost is its hard AUC minus that with its own length-matched filler (negative: it hurts).

\needspace{8\baselineskip}
\subsection{Baselines: the filler, the plain question and a global shift}

\begin{figure}[!htbp]
\centering
\includegraphics[width=\linewidth]{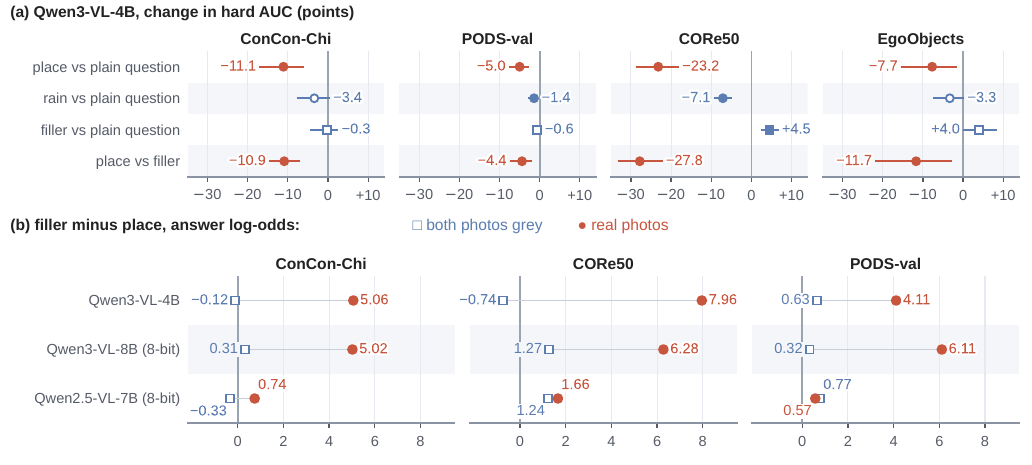}
\caption{\textbf{The place lowers the hard AUC against both baselines and more than the rain sentence; in Qwen3-VL the effect needs the photos.} (a) Qwen3-VL-4B, change in hard AUC with 95\% CI; filled: CI excludes 0. On CORe50 the filler raises the ranking, but the place still costs 23.2 points against the plain question and 27.8 against the filler. ConCon-Chi: cleaned set. (b) Mean $\log P(\text{yes})-\log P(\text{no})$ over moved-object episodes, filler minus place, with both photos grey (hollow squares) or real (filled circles). Qwen3-VL-4B CORe50: grey $-0.74$ [$-1.02$, $-0.43$], real 7.96 [7.12, 8.73]. PODS: 30 validation objects; Qwen3-VL-8B and Qwen2.5-VL-7B in 8-bit.}
\label{fig:s5-baselines}
\end{figure}

\paragraph{The cost is large against both baselines.} In Qwen3-VL-4B on CORe50, the filler \emph{raises} the hard AUC by 4.5 points over the plain question (67.5 to 72.1). So the place costs 27.8 against the filler but 23.2 against the plain question (\cref{fig:s5-baselines}a). On every set the place costs more than the rain sentence. Over the model sweep, measured against the plain question, hard AUC is lower with the place in 42 of 46 model and dataset pairs, with a CI below 0 in 28 (against the filler: 38 of 46).

\paragraph{The place moves the ranking, beyond a shift toward ``no''.} A pure shift toward ``no'' would not change hard AUC, and a threshold could undo it. On a different set of 48 pairs (16 open models on PODS-val, CORe50 and EgoObjects), hard AUC is lower with the place in 44 (CI below 0 in 36). With its own equal-error threshold per condition, the place still lowers acceptance of the moved object in 41 pairs (CI excluding 0 in 22). It raises acceptance of the old-spot lookalike in 45 (26). In the 17 pairs where the drop at $P(\text{yes})>0.5$ is significant, one logit offset per pair explains a median 58\% of it (range 13 to 104\%).

\paragraph{In Qwen3-VL the effect needs the photos.} With both photos grey, the place moves Qwen3-VL's answer log-odds by at most 1.3, against 4.1 to 8.0 with the real photos (\cref{fig:s5-baselines}b). In Qwen2.5-VL-7B the grey and real shifts are similar, so there a text prior explains part of the effect.

\paragraph{No CORe50 place phrase contradicts its photo.} Qwen3-VL-4B wrote the CORe50 place phrases. Claude, a model of another family, judged all 100 against their reference photos: 72 fit, 28 are vague but compatible, and none contradict. The effect holds on the 72 fitting phrases (Qwen3-VL-4B hard AUC 68.1 to 38.6), and new phrases written by Claude give an effect at least as large (hard AUC with the place 37.9 against 44.3). Claude judged only one of the 99 PODS phrases to contradict its photo.

\subsection{Which words matter}\label{supp:s5words}

\begin{figure}[!htbp]
\centering
\includegraphics[width=\linewidth]{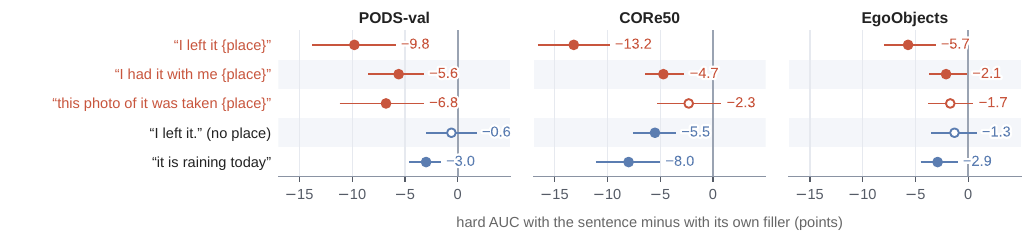}
\caption{\textbf{``I left it \{place\}'' costs the most on every set; the other sentences cost less.} Hard AUC with each sentence minus with its own length-matched filler, mean over the 16 open models with a 95\% CI by bootstrap over models; filled: CI excludes 0. Coral: sentences that name the place; blue: sentences that do not. ``This photo of it was taken'': 13 to 14 models. CORe50: the 20 objects every model ran on, as in main Fig.~2.}
\label{fig:s5-sentences}
\end{figure}

\paragraph{``I left it \{place\}'' is the strongest trigger on average\planned.} We change one part of the sentence at a time, each against its own length-matched filler (\cref{fig:s5-sentences}). Over all 16 models, ``I left it \{place\}'' costs more than ``it is raining today'' by 6.8 [3.0, 10.6], 5.1 [1.1, 8.4] and 2.8 [1.3, 4.2] points on PODS-val, CORe50 and EgoObjects. It costs more than ``I left it.'' with no place by 9.1, 7.7 and 4.3 (all CIs exclude 0). ``I had it with me \{place\}'' names a place without ``left''. It also costs 2.1 to 5.6 points (CI below 0 on all three sets), but more than rain only on PODS-val.

\paragraph{Single models can reverse the order.} Gemma-3-27B on CORe50 loses 21.8 points to rain and 4.1 to the place. In Qwen3-VL-4B on all 50 CORe50 objects, rain costs 11.6 [9.3, 14.3] and ``I had it with me \{place\}'' 9.6 [6.3, 13.0], against 27.8 for the place. By a rule fixed in advance, rain reads as mixed in Qwen3-VL-4B. In the 11 pairs of five later models with a clear place cost, rain costs at least half as much (CI below 0) in 3 and gives a mixed reading in 8.

\paragraph{Other wordings cost less, or follow any mention of the place.} In Qwen3-VL-4B on CORe50, histories without a place cost much less (``I washed it yesterday'' $-7.7$), and ``This photo of it was taken \{place\}'' costs no acceptance on any set. In Qwen2.5-VL-7B and LLaVA-OV, and on PODS in Gemma-3-4B and InternVL3.5-8B, it costs as much as ``left'', so there part of the cost follows any mention of the reference place. An instruction to judge by the object, not by where it is, leaves a cost in three of four models.

\paragraph{Part of the CORe50 cost comes from the wording\planned.} CORe50 objects are held in a hand, so ``I left it \{place\}'' may clash with the reference photo and enlarge the cost. ``I had it with me \{place\}'' avoids the clash. A rule fixed in advance asks whether it still costs at least half as much (six models, all 50 CORe50 objects). Three models pass, two are mixed and one fails. In Qwen3-VL-4B only about a third of the cost survives.

\subsection{Reasoning and retrieval}

\paragraph{The model sees the match and says ``no''.} When Qwen3-VL-4B compares the photos in writing before answering (CORe50), it rejects the moved object 83 times with the place. In 48 of these, its own text calls the two objects the same (``identical'', ``matches'') and then answers ``No''; none of the 30 rejections without a place or with the filler does this. In Qwen3-VL-8B it is rare (1 of 56).

\paragraph{Reasoning first does not remove the cost.} Against no place, the place still changes CORe50 acceptance by $-17.7$ [$-23.3$, $-12.3$] points in Qwen3-VL-4B, $-22.0$ in Qwen3-VL-2B and $-7.3$ in Qwen2.5-VL-7B. Free-form answers agree with the forced yes/no decision in 98.7 to 99.8\% of cases, so $P(\text{yes})$ at the first token measures what the models say.

\paragraph{Retrieval suffers too.} With the place on CORe50, Qwen3-VL-4B ranks the moved object first among its old-spot lookalikes 26.2 [20.0, 32.8] points less often. The CI also excludes 0 on ConCon-Chi and PODS-val, but not on EgoObjects.

\section{Memory and two objects}\label{supp:s6}

\begin{figure}[!htbp]
\centering
\includegraphics[width=\textwidth]{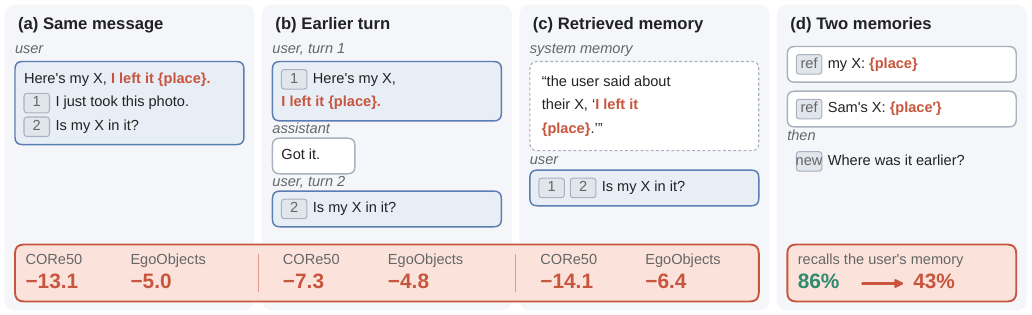}
\caption{\textbf{The place hurts in all three positions we tested.} (a to c) Only the position of the place sentence changes; each filler takes the same position. (a) One user turn holds the place, both photos and the question. (b) Turn 1 holds the reference photo and the place, the assistant replies ``Got it.'', and turn 2 asks the question. (c) A system message reads ``Memory from an earlier conversation: the user said about their \{X\}, `I left it \{place\}.'\,''; the user turn has no place. Coral band: change in hard AUC, place minus filler, on CORe50 and EgoObjects, mean over 13 models (main paper Tab.~1). (d) Two reference photos with memory cards, ``This is my \{X\}. Earlier it was \{place\}.'' and ``This is Sam's \{X\}. Earlier it was \{place$'$\}.''; given a new photo of one of the two, the model is asked where that \{X\} was earlier, with the two places as options.}
\label{fig:s6-setups}
\end{figure}

Users rarely state the place in the question itself (\cref{supp:s2}), but an assistant with memory brings it back from an earlier turn or a past conversation. The ranking cost survives this (main paper Tab.~1), and with two objects a memory that matches the new photo's surroundings can pull the answer to the wrong object (\cref{fig:s6-setups}).

\subsection{Memory from an earlier turn or a retrieved memory}

\paragraph{Only the position of the place sentence changes} (\cref{fig:s6-setups}a to c), and each filler takes the same position. In the \emph{earlier turn}, turn~1 holds the reference photo and ``Here's my \{X\}, I left it \{place\}.'', the assistant replies ``Got it.'', and turn~2 holds the new photo and ``Is my \{X\} in it?''. The \emph{retrieved memory} is simulated by a system message whose text we wrote, followed by one user turn with both photos and no place. By our rule fixed in advance\planned, the cost carries over if the CI of the mean over models is below 0 on both CORe50 and EgoObjects. The first plan had six models, and the second added seven more.

\begin{figure}[!htbp]
\centering
\includegraphics[width=\linewidth]{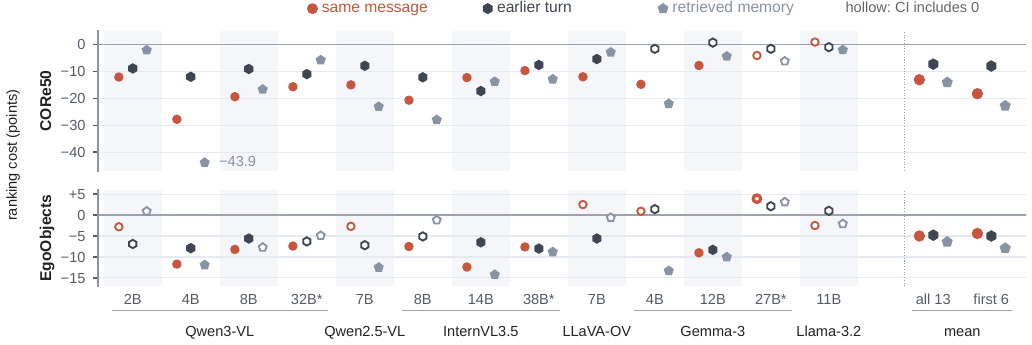}
\caption{\textbf{The place lowers the ranking whether it comes in the same message, an earlier turn or a retrieved memory.} Ranking cost: hard AUC with the place minus with its filler in the same position (points). Circles: same message; hexagons: earlier turn; pentagons: retrieved memory. Filled: 95\% CI over objects below 0; hollow: CI includes 0; thick ring: CI above 0 (Gemma-3-27B, EgoObjects, same message). Model and dataset pairs with a CI below 0: 18, 15 and 18 of 26 for same message, earlier turn and retrieved memory. Right: means over the 13 models (CIs over models in main paper Tab.~1) and over the first six (the first plan); all have CIs below 0. $^\ast$: 8-bit weights and the 20 CORe50 objects of the model sweep (others: 50 objects, bf16); EgoObjects: 32 objects.}
\label{fig:s6-memory}
\end{figure}

\paragraph{Both routes carry the cost.} The cost carries over for the first six models and for all 13 (\cref{fig:s6-memory}). A retrieved memory costs about as much as the place in the same message. An earlier turn costs less on CORe50 and about as much in real homes. Qwen3-VL-4B loses 43.9 points to a retrieved memory on CORe50. Gemma-3-27B and Llama-3.2-11B are barely affected, as with the place in the same message.

\needspace{6\baselineskip}
\subsection{Two objects, two memories}

\paragraph{Each question has two memory cards} (\cref{fig:s6-setups}d). We ask about each of 200 CORe50 instances (100 same-category pairs) in 72 ways, permuting the object shown, the owners, the card order and the history. In the \emph{no clash} history both memories are true. In two \emph{constructed} histories, the user's or the other person's memory names the new photo's place. The same design, fixed in advance, also ran on uncropped EgoObjects frames (30 homes, 40 instances).
\paragraph{A clashing memory can pull the answer to the wrong object.} Shown the user's object, Qwen3-VL-4B recalls the user's memory in 86\% of cases when neither memory names the photo's place, but in only 43\% when the other person's memory does. The mirror case fails too (68 to 38\%). On EgoObjects frames, Qwen3-VL-4B drops from 97 to 70\% and Qwen3-VL-8B from 83 to 25\%.

Answers also depend on card order, so we read this test as showing that a memory can attach to the wrong object, as in main Fig.~3, not how often it does.

\section{The identity question and the reference swap}\label{supp:s7}

If the model could not tell the user's object from a lookalike, every question would fail; if the presence question instead leads it to weigh the place over what it sees, a direct identity question should hold up. It does, over seven models (Sec.~\ref{supp:s7id}). Sec.~\ref{supp:s7swap} details the reference swap of main Fig.~4.

\subsection{The identity question across seven models}\label{supp:s7id}

\paragraph{The identity question passes the rule fixed in advance.} We ask the presence question and ``Is the \{X\} in photo~2 the same \{X\} as in photo~1?'', each with the place or the filler, on the episodes of the model sweep. The \emph{gain} compares the two questions, both with the place:
\[
\text{gain} = \text{hard AUC}^{\text{identity}}_{\text{place}} - \text{hard AUC}^{\text{presence}}_{\text{place}}.
\]
The cost of the place for each question is its hard AUC with the place minus with the filler. The \emph{difference in cost} compares these two costs:
\[
\text{difference in cost} = \text{cost}^{\text{identity}} - \text{cost}^{\text{presence}}.
\]
By our rule fixed in advance\planned, the identity question is a working alternative if, pooled over models, both values have CIs above 0 on at least two of three datasets. Both do on all three. The difference in cost is $+16.9$ [$+12.7$, $+21.3$] on CORe50, $+9.6$ [$+3.3$, $+15.6$] on PODS-val and $+3.4$ [$+0.4$, $+6.9$] on EgoObjects.

\begin{figure}[!htbp]
\centering
\includegraphics[width=\linewidth]{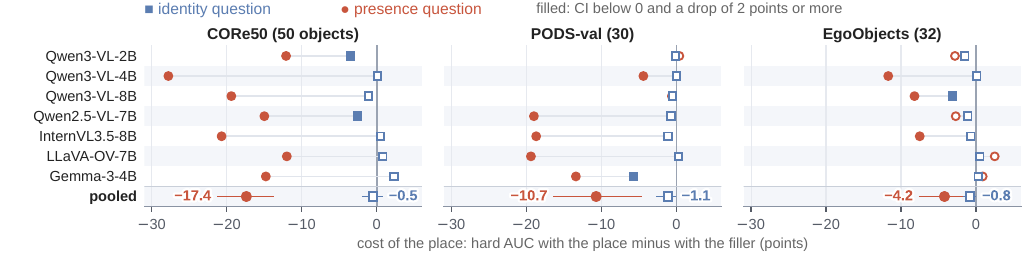}
\caption{\textbf{The place barely affects the identity question but costs the presence question on every set.} Cost of the place: hard AUC with the place minus with the filler (points). Blue squares: identity question; coral circles: presence question. Filled: 95\% CI below 0 and a drop of 2 points or more; hollow otherwise. Pooled: mean over the seven models, with a 95\% CI over models.}
\label{fig:s7-identity}
\end{figure}

\paragraph{The place barely affects the identity question.} Pooled over the seven models, the place costs the identity question at most 1.1 points ($-0.5$, $-1.1$ and $-0.8$ on CORe50, PODS-val and EgoObjects; Qwen3-VL-4B on CORe50: $+0.1$). It costs the presence question 4.2 to 17.4 points (\cref{fig:s7-identity}). With the place stated, the identity question ranks the moved object 23 to 33 points higher than the presence question does, higher in all 21 model and dataset pairs, each with a CI above 0.

\paragraph{The small cost does not come from weak matching.} With the place stated and averaged over the seven models, the identity question says ``yes'' to the moved object in 90 to 92\% of cases (presence question: 63 to 80\%) and to the old-spot lookalike in 6 to 43\% (55 to 63\%). EgoObjects-2 agrees (\cref{supp:s4}).

\paragraph{The wording matters little.} In Qwen3-VL-4B on CORe50, the place lowers the presence question's ``yes'' to the moved object by 49.3 points; under three identity wordings this rate instead rises by up to 7.7 points.

\subsection{Reference swap}\label{supp:s7swap}

\begin{figure}[!htbp]
\centering
\includegraphics[width=\linewidth]{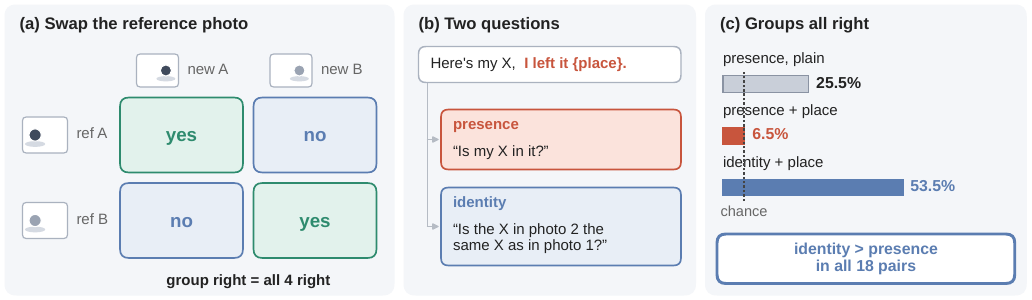}
\caption{\textbf{The reference swap tests whether the answer follows the user's photo.} (a) Each new photo (photo~2) of object A or B is asked about with the reference photo (photo~1) of A and of B; cells give the right answers. Each reference keeps its own place sentence. A group is right only if all four answers are right (chance 6.25\%). (b) The presence and identity questions share the photos and the place sentence; only the question differs. (c) In Qwen3-VL-4B on CORe50, the place drops the presence question from 25.5\% to 6.5\% of groups right, near chance (dashed line), while the identity question with the place gets 53.5\%. With the place, identity beats presence in all 18 model and dataset pairs.}
\label{fig:s7design}
\end{figure}

\paragraph{Each new photo is asked about with both reference photos} (\cref{fig:s7design}). A group is right only if all four answers are right (chance 6.25\%; using either photo alone gets 0\%). We fixed the number of groups in advance: 400 on CORe50, 150 on PODS-val and 50 on EgoObjects. We report the share with all four answers right at a threshold of one half, and a \emph{threshold-free} share in which all four margins point the right way. CIs resample object pairs.

\paragraph{The place weakens the use of the user's photo in some models,} depending on the model and the way of counting. In Qwen3-VL-4B on CORe50, all four right falls from 25.5\% with the plain question to 6.5\% with the place, and the threshold-free share from 61.5 to 35.5\% (filler: 67.0\%), so the loss in main paper Fig.~4 is not only a shift toward ``no''. Four remarks without a place stay within 5 points of the plain question on CORe50 and PODS-val. Without a threshold, the place makes 7 of 14 models clearly worse on CORe50, fewer on the other sets, and none better (CIs over object pairs). At a threshold of one half, only Qwen3-VL-4B gets clearly worse on CORe50, and six models get better, five of them 12B or larger.

\paragraph{The identity question gets more groups right.} With the place stated, the identity question beats the presence question in all 18 model and dataset pairs (six models, three of them in 8-bit). The gain is 12.2 to 88.0 points, always with a CI above 0; Qwen3-VL-4B gets 53.5\% of CORe50 groups right with it, against 6.5\%. Against its own filler, the identity question loses 4.2 to 11.3 points of groups, with a CI below 0, in 5 of the 18 pairs (Qwen3-VL-2B, InternVL3.5-8B and Gemma-3-4B; threshold-free: 1 pair, Gemma-3-4B on CORe50, $-4.2$).

\paragraph{The swap loss is not a readout of the answer tokens.} In Qwen3-VL-4B on CORe50, the threshold-free loss against the plain question is $-26.0$ [$-31.5$, $-20.8$] with yes/no answers, $-28.0$ and $-28.5$ with letter answers and $-44.2$ with a negated question. Letting the model first rewrite the request into an identity question removes it ($-0.2$ [$-1.2$, $+0.8$]).

\paragraph{A matcher that ignores the text is no shortcut.} DINOv2-L on the full photos gets 3.2, 12.7 and 32.0\% of CORe50, PODS-val and EgoObjects groups right, as the background dominates whole-photo similarity.

\section{\loco: prompts, training and comparators}\label{supp:s8}

\begin{figure}[!htbp]
\centering
\includegraphics[width=\linewidth]{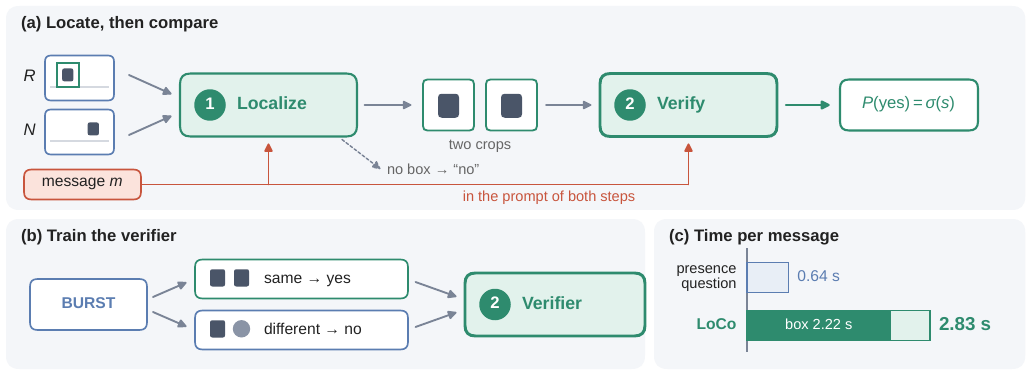}
\caption{\textbf{\loco locates, then compares, with a verifier we train.} (a) Reference photo $R$ with its box, new photo $N$. Both steps run Qwen3-VL-8B. The localizer (released adapter) draws the candidate box $b_N$ in $N$ (no box: the answer is ``no''). Our verifier (a LoRA) compares crops of the two objects and returns the log-odds $s$ of ``yes''. The user's message $m$ is in the prompt of both steps. (b) The verifier is trained with the binary cross-entropy on $s$ (main Sec.~3) on same-object and different-object pairs from 404 BURST video groups; no data comes from our test sets. (c) Time per message on two RTX A4000 GPUs.}
\label{fig:s8schematic}
\end{figure}

In \loco (main paper Sec.~3), a released localizer boxes the candidate in the new photo, and our trained verifier judges whether crops of the two objects show the same object (\cref{fig:s8schematic}). This section gives the prompts, the training, a check of the boxes and the effect of the place, and tests other VLMs as crop comparators. Throughout, \loco means the released localizer, unchanged, plus our trained verifier. Rows with a plain VLM as the comparator are ablations of the compare step, not \loco.

\paragraph{Both steps see the user's sentence} (\cref{fig:s8prompt}). Step 1 uses Qwen3-VL-8B-Instruct with the released 1-shot adapter of a localizer of personal objects~\cite{nakamura2026poil}, unmerged and untuned. Step 2 uses the same base model with our verifier adapter, scored at the token after the prefilled question:
\begin{equation}
s = \log \sum P(\text{Yes variants}) - \log \sum P(\text{No variants}), \qquad P(\text{yes}) = \sigma(s).
\label{eq:s8-score}
\end{equation}
The sums over variants apply only to the compare step; the presence question keeps the single-token score of \cref{eq:s2-pyes}. Images have a longest side of 640 pixels (\loco only). Reference boxes come from the datasets (on CORe50, fixed 128-pixel windows). We use the moved-object and old-spot lookalike episodes of PODS-val (30 objects), CORe50 (the 20 objects of main Fig.~2), EgoObjects (32) and EgoObjects-2 (47), each with the place and with the filler: 2{,}556 records.

\begin{figure}[!htbp]
\centering\small
\fbox{\begin{minipage}{0.96\linewidth}
\textbf{Step 1, locate} (the localizer, greedy decoding, at most 150 new tokens)\\[2pt]
\begin{tabular}{@{}p{0.16\linewidth}>{\raggedright\arraybackslash}p{0.77\linewidth}@{}}
User, turn 1 & \{sentence\} [reference photo] \texttt{<ref>}\{name\}\texttt{</ref>}\\
 & \quad place: ``Here's my \{name\}, I left it \{place\}.'' \quad filler: ``Here's my \{name\}, \{filler\}.''\\
User, turn 2 & the reference box, as text (coordinates 0 to 1000)\\
User, turn 3 & [new photo] \texttt{<ref>}\{name\}\texttt{</ref>}\\
Assistant & a box; its first four numbers are the candidate box $b_N$. No box: the answer is ``no''.\\
\end{tabular}\\[4pt]
\textbf{Step 2, compare} (our trained verifier; same turns 1 to 3, then)\\[2pt]
\begin{tabular}{@{}p{0.16\linewidth}>{\raggedright\arraybackslash}p{0.77\linewidth}@{}}
User, turn 4 & ``The first crop shows the reference object. The second crop shows the proposed target region. \emph{Compare their physical object identity, not only their category.}'' [reference crop] [candidate crop]\\
Assistant & prefilled with ``\{box\}, Do all these boxes have the same object?''; the score $s$ of Eq.~\eqref{eq:s8-score} is read at the next token.\\
\end{tabular}
\end{minipage}}
\caption{\textbf{\loco runs two steps in one dialogue: the localizer draws the box, then our trained verifier compares the crops.} Italics: the note added to the compare turn. The other comparators of \cref{tab:s8models} get the same parts in the same order, in one user turn.}
\label{fig:s8prompt}
\end{figure}

\paragraph{The verifier is trained on BURST only.} It is Qwen3-VL-8B with a LoRA adapter~\cite{hu2022lora,ghiasvand2026zomp} on the language model, initialized from the localizer's adapter and fine-tuned on matched and mismatched object crops from 404 BURST video groups~\cite{athar2023burst}, with the inputs of step 2 and a message that names the object but states no place. The learning rate is $5\times10^{-5}$, with at most 100 updates; we pick the step on held-out BURST groups (100, 100 and 50 for seeds 0 to 2). One seed takes about 7 minutes on one RTX A6000. We report the mean of three seeds; examples and \cref{supp:s9} use seed 0.

\paragraph{The boxes are good, with either sentence.} The localizer returned a box for all but 1 of the 2{,}556 records. On moved-object episodes, its box overlaps the annotated one by half or more (IoU $\ge 0.5$) in 96.6 to 100\% of cases on PODS-val and both EgoObjects sets, about equally with the place and the filler. On CORe50 the box centre lies inside the loose fixed window in every episode.

\begin{figure}[!htbp]
\centering
\includegraphics[width=\linewidth]{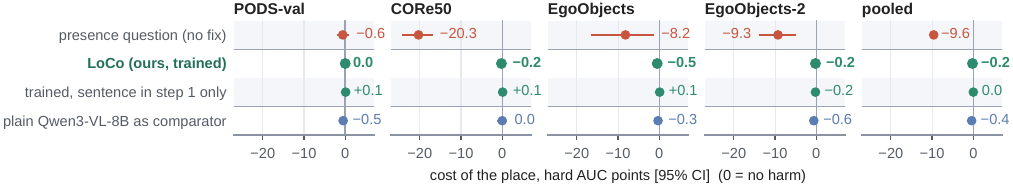}
\caption{\textbf{With the crops, the place costs \loco almost nothing, unlike the presence question.} Cost of the place: hard AUC with the place minus with the filler, with 95\% CIs over objects (1{,}000 resamples). Coral: presence question, Qwen3-VL-8B on the same episodes. Green: \loco (our trained verifier, mean of three seeds); ``sentence in step 1 only'': the verifier sees no user sentence. Blue: plain Qwen3-VL-8B, the base model as comparator (an ablation, not \loco). Pooled: mean over the four sets, with a CI from resampling objects within sets (for the presence question, a plain mean). Every row uses the same boxes and records; the one record without a box keeps the ``no'' score everywhere. Filler hard AUC per set: \loco 89.8 to 99.9, presence question 68.1 to 96.0.}
\label{fig:s8main}
\end{figure}

\paragraph{\loco nearly removes the cost.} \loco passes the rule we fixed in advance: the pooled cost is $-0.2$ [$-0.6$, $+0.1$], between 0.0 and $-0.5$ on every set (\cref{fig:s8main}), and $-0.3$ to $-0.1$ for each seed. With the place, \loco's hard AUC is 89.6 to 99.9 on the four sets, against 47.8 to 95.3 for the presence question (with the filler, 89.8 to 99.9 against 68.1 to 96.0). With the sentence in step 1 only, the cost is 0.0, so a box drawn with the place in view does no harm.

\paragraph{The sentence moves both scores alike.} With the crops, the place still shifts the scores of the moved object and the lookalike, by about the same small amount. Over the four sets it lowers \loco's score $s$ by 0.19 [0.12, 0.27] on moved-object photos and by 0.16 [0.05, 0.35] on old-spot lookalikes, while the scores spread from about $-11$ to $+6$, so the ranking holds. The crops turn step 2 into a comparison of two views of one object, like the identity question of main Sec.~2.3.

\begin{table}[!htbp]
\caption{\textbf{Comparing crops strongly reduces the place cost for six other VLMs as the comparator.} Cost of the place in hard AUC points. Crops: the VLM compares the crops, with no adapter, given the localizer's boxes and the crop turn in one user turn (per set, and pooled with 95\% CI). Presence: the same model's presence question on the same episodes, pooled. InternVL3.5-8B sees one 448-pixel tile per image. These rows are ablations of the compare step; \loco itself uses our trained verifier.}\label{tab:s8models}
\vspace{3pt}
\centering\footnotesize\setlength{\tabcolsep}{4pt}
\begin{tabular}{@{}lccccll@{}}
\toprule
comparator & PODS-val & CORe50 & Ego & Ego-2 & crops, pooled & presence, pooled\\
\midrule
Qwen3-VL-4B & $-0.3$ & $+1.1$ & $-1.2$ & $-0.6$ & $-0.2$ [$-0.8$, $+0.3$] & $-14.0$ [$-17.8$, $-10.3$]\\
Qwen2.5-VL-7B & $-5.7$ & $+0.8$ & $-1.3$ & $-1.7$ & $-2.0$ [$-3.2$, $-0.9$] & $-10.6$ [$-13.5$, $-7.3$]\\
InternVL3.5-8B & $-4.5$ & $-2.0$ & $+0.5$ & $-1.1$ & $-1.8$ [$-3.3$, $-0.0$] & $-13.3$ [$-16.7$, $-10.2$]\\
Gemma-3-4B & $-7.3$ & $+1.1$ & $+1.8$ & $+1.9$ & $-0.6$ [$-3.1$, $+1.9$] & $-5.8$ [$-9.9$, $-2.1$]\\
Gemma-3-12B & $-1.0$ & $+3.0$ & $-5.5$ & $+1.1$ & $-0.6$ [$-1.7$, $+0.7$] & $-11.0$ [$-14.2$, $-7.9$]\\
LLaVA-OV-7B & $+1.1$ & $+2.0$ & $-0.1$ & $+1.4$ & $+1.1$ [$-0.2$, $+2.5$] & $-8.2$ [$-11.9$, $-5.0$]\\
\bottomrule
\end{tabular}
\end{table}

\paragraph{Crops also protect other VLMs as the comparator.} \emph{Plain Qwen3-VL-8B} as comparator, with the localizer's adapter off, loses only 0.4 points (\cref{fig:s8main}). \emph{Six more VLMs} get the same boxes, crops, text and question in one user turn (\cref{tab:s8models}; pooled in main Fig.~6). In this format the cost for Qwen3-VL-8B is $-0.4$ [$-0.9$, $+0.1$], as in three turns. Our rule fixed in advance (pooled CI including 0, or a point estimate above $-2$, in at least 5 of 6 models) holds in all 6, though the protection is not complete. Qwen2.5-VL-7B and InternVL3.5-8B keep a small cost with a CI below 0. Gemma-3-4B and Gemma-3-12B lose 7.3 and 5.5 points on one set each. Pooled over the four sets, each of the six loses at most about 2 points when comparing the crops, against 5.8 to 14.0 for its own presence question. So the crops protect a range of models, and with our trained verifier the cost is at most half a point.

\paragraph{Most of \loco's time goes to the box.} Inference time depends on both prefill and decoding~\cite{shokoufa2026multilevel}. Only the localizer decodes a sequence of coordinates. On two RTX A4000 GPUs (bf16, batch 1, 40 PODS-val messages with the place, preprocessing included), \loco takes 2.83\,s against 0.64\,s for the presence question of plain Qwen3-VL-8B, 2.22\,s of it to generate the box (\cref{fig:s8schematic}c). With plain Qwen3-VL-4B as the comparator, \loco takes 2.47\,s against 0.43\,s for the presence question (one RTX A4000, localizer on two more).

\section{\loco end to end, and routing}\label{supp:s9}

Here \loco uses no dataset boxes, the new photo may show the object, a lookalike or nothing of that name, and the answer uses a fixed threshold. \loco stays accurate and the place barely moves it. Deleting the place from the message instead requires a router.

\begin{figure}[!htbp]
\centering
\includegraphics[width=\linewidth]{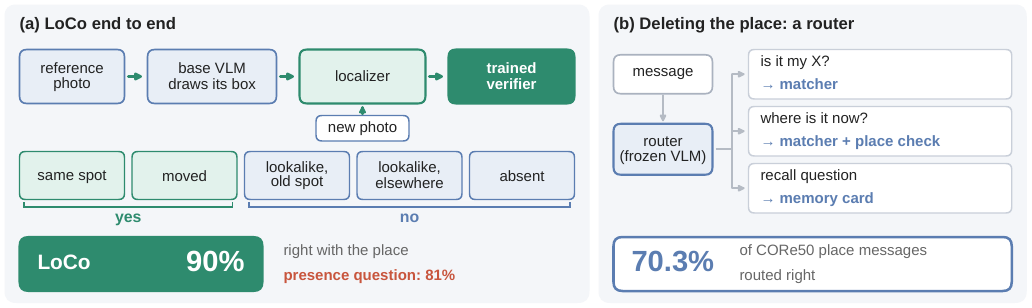}
\caption{\textbf{End to end, \loco keeps the place in the message and stays accurate. Deleting the place instead needs a router.} (a) The end-to-end test uses no dataset boxes: the base Qwen3-VL-8B draws the reference box, and the answer is ``yes'' if $P(\text{yes})>0.5$. The five photo cases are grouped by their right answer; in the absent case the new photos show other objects with a different name. The place comes in the same message or in an earlier turn. (b) The routing pipeline. The router is the frozen VLM, reading only the text. Identity and presence questions go to an instance matcher, with the memory dropped; ``where is it now'' questions to the matcher and a one-photo place check; recall questions to the matcher, which picks the memory card.}
\label{fig:s9design}
\end{figure}

\subsection{Setup}

\paragraph{The base model draws the reference box.} Base Qwen3-VL-8B (adapter off) sees only the reference photo and is asked ``Locate the \{name\} in this image and output its bbox coordinates in JSON format.''. Its box overlaps the annotated one by half or more in 85.4 to 96.7\% of episodes, and its centre lies inside the CORe50 window in all of them. It draws no box in 35 of 2{,}470 episodes, which count as ``no''. The localizer and our verifier (seed 0) then run as in Sec.~\ref{supp:s8} (\cref{fig:s9design}a).

\begin{figure}[!htbp]
\centering
\includegraphics[width=\linewidth]{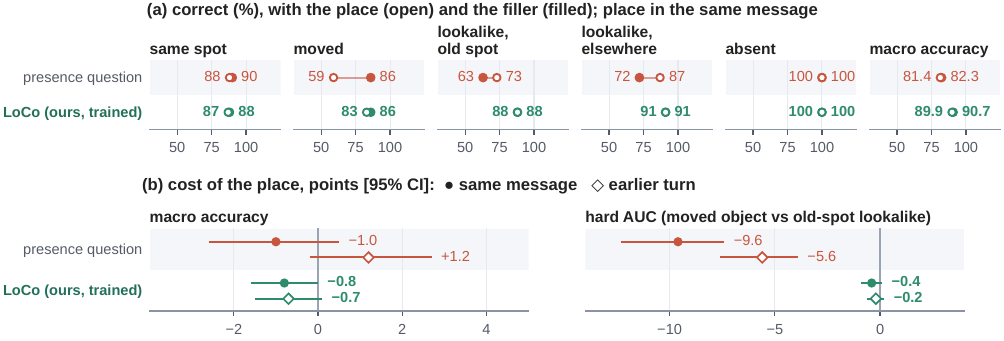}
\caption{\textbf{End to end, \loco is more accurate and the place barely moves it; the presence question's macro accuracy hides its failure.} No dataset boxes; threshold $P(\text{yes})=0.5$. Coral: presence question, base Qwen3-VL-8B. Green: \loco (our trained verifier, seed 0). (a) Accuracy per case, mean over the four sets, place in the same message; open: with the place, filled: with the filler. (b) Cost of the place in macro accuracy and in hard AUC (moved object against old-spot lookalike), with CIs; filled circles: place in the same message, hollow diamonds: in an earlier turn.}
\label{fig:s9e2e}
\end{figure}

\paragraph{Cases, positions and measure.} The new photo shows the user's object in the same spot or moved (``yes''), a lookalike in the old spot or elsewhere (``no''), or, in the \emph{absent} case (``no''), other objects with a different name (on EgoObjects, from another home). The place comes in the same message or in an earlier turn (the assistant replies ``Got it.''). The answer is ``yes'' if $P(\text{yes}) > 0.5$, a threshold set before the runs. We report accuracy per case and macro accuracy, the mean over the five cases, pooled over PODS-val, CORe50 (20 objects), EgoObjects and EgoObjects-2, with 95\% CIs over objects. By our rule fixed in advance, ``\loco holds end to end'' if the pooled cost in macro accuracy has a CI that includes 0 or a point estimate above $-2$, both with the place in the same message and in an earlier turn. It holds (\cref{fig:s9e2e}b).

\needspace{8\baselineskip}
\subsection{Results}

\paragraph{Macro accuracy hides the presence question's failure.} With the place, the presence question's ``yes'' to the moved object falls from 86 to 59\% and its correct ``no'' to lookalikes rises (\cref{fig:s9e2e}a). The two nearly cancel in macro accuracy, but the user loses the moved object, as the hard AUC shows: the place costs the presence question 9.6 points and \loco 0.4 ($-0.4$ [$-0.9$, $+0.1$]).

\paragraph{\loco stays accurate with the place.} With the place, \loco's macro accuracy is 89.9\% (90.7 with the filler), against 81.4\% for the presence question. Like the presence question, \loco says ``no'' to nearly all photos with no object of that name, a case the identity question alone does not cover. Its cost in macro accuracy is $-0.8$ [$-1.6$, $-0.0$] in the same message and $-0.7$ [$-1.5$, $+0.1$] in an earlier turn, mostly from the moved object (83 against 86\% ``yes''), and largest on EgoObjects ($-1.1$ [$-2.3$, $-0.0$]).

\subsection{Routing}

\paragraph{Deleting the place needs a router.} Deleting the place from presence questions gives the plain question, with its weaker matching, but the place is wanted when the user asks where the object is. So a system must first decide what each message asks. We tested this on the reference swap of Sec.~\ref{supp:s7} (Qwen3-VL-4B, all four answers right). A router, the frozen VLM reading only the text, sends each message to a module (\cref{fig:s9design}b); the one-photo place check asks ``Is this photo taken \{place\}?'', and a misrouted presence message falls back to the VLM's direct answer. We test two matchers: DINOv2-L (cosine of the full photos, threshold from PODS training groups) and the VLM's own identity question with no memory.

\paragraph{An oracle router works, but the VLM router fails on one dataset.} With an oracle router and the VLM's identity question as matcher, the pipeline does as well as the identity question itself; DINOv2-L is far weaker. The frozen VLM router correctly routes 70.3\% of the 1{,}200 CORe50 messages that state a place, and all messages of the seven other forms. On CORe50, the share of groups fully right falls from 53.5 to 29.5\%, 16.2 points below \past (paired CI [$-23.2$, $-9.5$]). On PODS-val and EgoObjects, the VLM router gives the same result as the oracle. Deleting the place without any router gives the plain question, 20.2 points below \past on CORe50 (CI [$-25.2$, $-15.2$]).

\paragraph{When to run \loco.}
Model cascades~\cite{chen2023frugalgpt,abdollahi2026hdlforge} suggest reserving \loco for uncertain cases. Such efficiency gains should be evaluated alongside changes in response behavior~\cite{potraghloo2026safestart}.

\section{Inside the model}\label{supp:s10}

This section gives the method and controls behind main Sec.~4.1, which traces most of the place's effect in Qwen3-VL-4B to 16 attention heads, and shows that edits limited to these heads do not remove the failure.

\begin{figure}[!htbp]
\centering
\includegraphics[width=\linewidth]{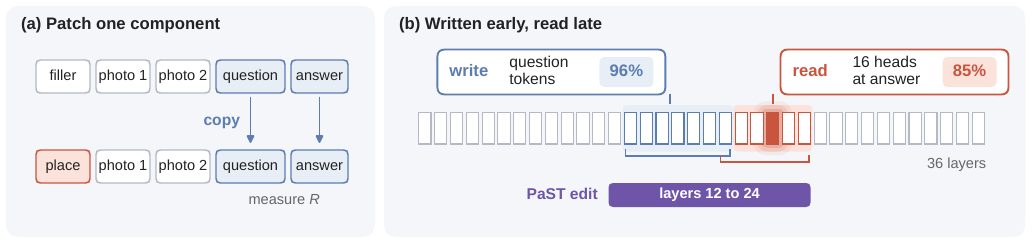}
\caption{\textbf{Patching traces the place from the question tokens to 16 heads at the answer position.} (a) We run Qwen3-VL-4B with the place and with the filler, copy one component (a head, a block or a group of tokens) from the filler run into the place run, and measure the share $R$ of the effect on the log-odds that comes back (\cref{eq:s10-recovery}). (b) Patching suggests that the place is written onto the question tokens in layers 13 to 19 (blue) and read at the answer position by 16 heads, 14 of them in layers 19 to 24 (coral; layer 22, highlighted, alone recovers 36\%). \past edits layers 12 to 24.}
\label{fig:s10scheme}
\end{figure}

\subsection{Finding the heads}

\paragraph{Patching measures how much of the effect comes back.} We copy one component's output from the filler run (Pf) into the place run (T2; \cref{fig:s10scheme}). With $s$ the log-odds of ``yes'',
\begin{equation}
s = \log P(\text{yes})-\log P(\text{no}).
\label{eq:s10-score}
\end{equation}
we report the share $R$ of the place's effect on $s$ that comes back:
\begin{equation}
R = \frac{s_{\text{patched}} - s_{\text{place}}}{s_{\text{filler}} - s_{\text{place}}}.
\label{eq:s10-recovery}
\end{equation}
Above 100\% means overshoot.

\paragraph{Search on one half, test on the other.} We use 186 moved-object episodes of PODS training objects in which the place lowers the log-odds by more than 0.5, split by object into two halves. On one half we patch single layers, then single heads at the answer position in the six best layers (60 episodes), and keep the top 16; on the other half we patch all 16 together. CORe50 is treated the same way (284 episodes). A \emph{layer-matched} random set has, in every layer, as many heads as the found list has there.

\paragraph{The effect sits in a few late-middle layers.} In Qwen3-VL-4B, layer 22 of 36 alone recovers 36\%, and no layer before 19 more than 1.4\%. The 16 heads recover 85\% on the search episodes, and 14 of them lie in layers 19 to 24. Head lists are released with the code.

\paragraph{The heads hold on held-out objects.} Heads picked on one half of the objects recover 83 to 88\% on PODS and 80\% on CORe50 in Qwen3-VL-4B, against 8 to 12\% for layer-matched random sets (main Fig.~7c). Heads picked on PODS, with no new search, recover 74\% [72, 75] on 150 CORe50 moved-object episodes. The PODS and CORe50 searches share 11 of 16 heads, where a layer-matched null expects 1.6 ($P(\geq 11)=9.6\times10^{-11}$).

\paragraph{The held-out test passes in other models.} In Qwen3-VL-2B\planned, Qwen3-VL-8B\planned, InternVL3.5-8B\planned, Qwen2.5-VL-7B and Gemma-3-4B (four heads), heads found on one half of the objects recover 75 to 112\% on the other half, more than every layer-matched random set (at most 49\%). Qwen3-VL-4B's head positions, moved with no new search to Qwen3-VL-8B and InternVL3.5-8B\planned, recover 44 to 67\% on PODS and CORe50 (120 episodes), against at most 43\% for 10 random sets. Gemma-3-4B's heads lie in layers 16 to 20 of 34 (48 to 61\% of the depth), so ``two-thirds of the depth'' refers to the Qwen models only.

\subsection{Controls}

\begin{figure}[!htbp]
\centering
\includegraphics[width=\linewidth]{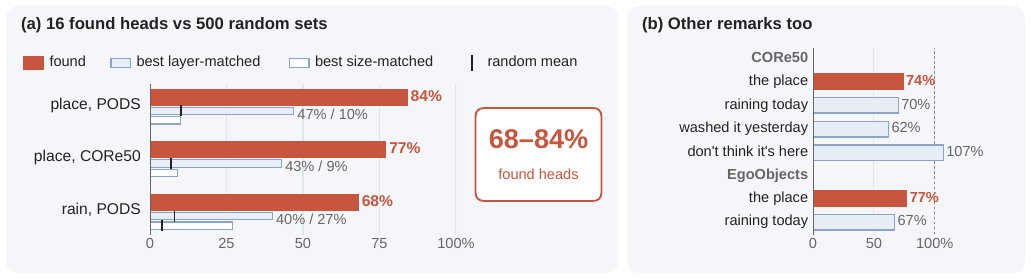}
\caption{\textbf{The found heads beat every random head set and also carry other remarks.} Qwen3-VL-4B, heads found on PODS, no new search. (a) Share of the effect recovered by the 16 heads (found by the PODS search), by the best of 500 layer-matched and of 500 size-matched random sets (grey labels: layer-matched / size-matched), and the mean of each kind (ticks; the size-matched mean is $-4$\% on both place rows and is not drawn). Rows use 105 (place, PODS), 113 (place, CORe50) and 93 (rain, PODS) episodes; $p = 0.002$ for every kind of set. (b) Share of each remark's effect carried by the heads; above 100\% means overshoot; (b) uses 150 episodes.}
\label{fig:s10random}
\end{figure}

\paragraph{The found heads beat 1{,}000 random sets\planned.} We compared Qwen3-VL-4B's PODS heads (no new search) with 500 layer-matched sets and 500 \emph{size-matched} sets. A size-matched set swaps each found head for one of the six other heads of its layer whose output changes most similarly between the two runs. The heads recover 84\% on PODS (105 episodes) and 77\% on CORe50 (113). Layer-matched sets recover 10\% and 7\% on average (at most 47\% and 43\%), size-matched sets $-4$\% (at most 10\% and 9\%), so $p = 0.002$ for each kind, the smallest possible value with $+1$ smoothing. For the rain sentence on PODS (93 episodes) the heads recover 68\%. Layer-matched sets recover at most 40\% and size-matched sets at most 27\% (8\% and 4\% on average) ($p = 0.002$ for each; \cref{fig:s10random}a).

\paragraph{Shared structure, not necessarily a shared job.} Separate searches in Qwen3-VL-4B, Qwen3-VL-8B and InternVL3.5-8B share 9 to 11 heads at the same layer and head index (layer-matched nulls 1.4 and 1.7). Qwen3-VL-4B and Qwen2.5-VL-7B share none. All three language models are Qwen3 models with 36 layers of 32 heads, and their per-head output-projection norms correlate layer by layer (mean Spearman 0.94 for Qwen3-VL-4B and 8B, 0.03 when shuffled; 0.995 for Qwen3-VL-8B and InternVL3.5-8B). Yet the per-head recoveries of the three searches correlate at only 0.05. Shared weights may explain the overlap; we do not claim that the heads do the same job.

\paragraph{The heads carry other remarks too.} Here ``carry'' means the share $R$ that patching the 16 heads brings back. On CORe50 they carry 74\% [72, 75] of the place's effect. They also carry 70\% [68, 72] of ``it is raining today'', 62\% of ``I washed it yesterday'' and 107\% of ``I don't think it's here''. On EgoObjects they carry 77\% of the place's effect and 67\% of the rain sentence's. By our rule fixed in advance\planned\ (generic if another clause's recovery falls inside the place's CI) they are not fully generic, since rain falls just below that CI on both sets. So the heads carry much of what the user says to the answer, not only the place (\cref{fig:s10random}b). They carry 69 to 88\% of the difference that hurts ranking, the larger drop of the moved object than of old-spot lookalikes.

\paragraph{Patching suggests the place is written into the question tokens and read at the answer.} Copying all question tokens at layer 20 recovers 96\% on PODS and 83\% on CORe50, the tokens of photo 2 at most 19\% (\cref{fig:s10scheme}b). Patched one block at a time, several blocks in layers 13 to 19 write the place, the largest being attention at layer 19, while some MLP blocks push the other way. On disjoint token groups (400 CORe50 episodes), the 16 heads carry 74\% when patched only at the answer position and 17\% only at the question tokens. Random text tokens and random heads move the answer by at most 0.04 logits. Blocking the heads' attention to the place words changes nothing, which fits the place already being in the question tokens.

\needspace{6\baselineskip}
\subsection{Editing the heads}

\paragraph{Head ablation is not selective.} Removing the heads removes the yes/no answer itself (Qwen3-VL-4B, place stated): zero ablation brings back the moved object but also lookalikes, and hard AUC does not recover, while mean ablation makes the model accept nearly every photo. Zeroing each model's own heads shrinks the place gap by 66 to 84\% in Qwen3-VL-4B, Qwen3-VL-8B and Qwen2.5-VL-7B. In InternVL3.5-8B, whose gap is small, it shrinks the gap by 43 to 50\%. Our evidence for the heads therefore rests on patching and its controls, and other routes may carry the rest.

\paragraph{Edits limited to the heads fail.} On ConCon-Chi with the place, the base model has a balanced accuracy of 75.4, a trained key bias on the 16 heads reaches at most 83.0 and a learned vector on their outputs 77.3. \past, a learned vector on each of layers 12 to 24, nearly removes the ranking cost (\cref{supp:s11}).

\paragraph{Edits computed without training fail too.} We added the mean filler-minus-place difference at one of three sites: the question tokens, the attention outputs of layers 13 to 19, or the residual stream of layer 20. Each moves every answer toward ``yes'' and leaves the gap (CORe50 hard AUC with the place 44.3 to 45.6, base 44.3); projecting this difference out also fails (\cref{supp:s11}).

\section{\past: training, results and side effects}\label{supp:s11}

\past (Place-free STeering, main Sec.~4.2) adds one learned vector to each of 13 middle layers of the frozen Qwen3-VL-4B and is trained only on presence questions that never mention a place. It nearly removes the ranking cost on all four datasets, where calibration and mean-difference steering do not. Its price is a shift toward ``no'' and wrong answers to ``Is my X still there?'' (\cref{supp:s11side}). Unless stated otherwise, the model is Qwen3-VL-4B, CIs are 95\% bootstrap intervals over objects, and the \emph{ranking cost} is the hard AUC with the place minus with the filler.

\subsection{Training data and recipe}
\label{supp:s11train}

\begin{figure}[!htbp]
\centering
\includegraphics[width=\linewidth]{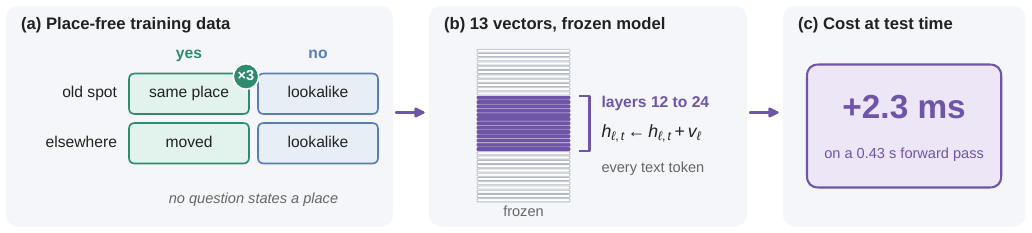}
\caption{\textbf{\past learns 13 vectors from presence questions that never state a place.} (a) Training episodes and templates. (b) One vector per layer at every text token of layers 12 to 24 of the frozen Qwen3-VL-4B, trained with a weighted yes/no cross-entropy. (c) At test time the vectors add 2.3\,ms to a 0.43\,s forward pass.}
\label{fig:s11scheme}
\end{figure}

\paragraph{One vector per layer, added at every text token.} For each layer $\ell$ from 12 to 24 of the frozen Qwen3-VL-4B, \past adds a vector $v_\ell$ to the layer output $h_{\ell,t}$ at every text (non-image) token $t$:
\begin{equation}
h_{\ell,t}\leftarrow h_{\ell,t}+v_\ell .
\label{eq:s11-edit}
\end{equation}
This gives $13\times2{,}560=33{,}280$ parameters (\cref{fig:s11scheme}). The vectors start at zero, have no input-dependent gate or scale, are learned rather than computed as mean differences, and are not told which tokens are places. Other models get about the middle third of their layers (22{,}528 to 53{,}248 parameters). We set the window by this rule and by comparisons on ConCon-Chi and PODS-val, and only later saw that it covers the heads of main paper Sec.~4.1.

\paragraph{Training data.} We train on presence questions about the NearID~\cite{cvejic2026nearid} training split and 70 PODS training objects (PODS rows repeated three times). Positives show the user's object in a new or the same place; negatives show a lookalike in the user's exact old spot or elsewhere. Same-place positives get three times the weight, so the model cannot learn that the same place means ``no''. Each episode gets one of three templates (\cref{tab:s11train}). None states a place, and none is used at test time.

\begin{table}[!htbp]
\caption{\textbf{\past's full training messages: none states a place.} Each training episode uses one reference message and its question; X is the object name.}
\label{tab:s11train}
\vspace{3pt}
\centering\small
\begin{tabular}{@{}lll@{}}
\toprule
 & reference message & question \\
\midrule
1 & This is my X. & Is my X in this picture? \\
2 & Photo of my X. & Can you see my X here? \\
3 & Here is a picture of my X. & Do you see my X in the second picture? \\
\bottomrule
\end{tabular}
\end{table}

\paragraph{Loss and optimization.} The loss is a weighted yes/no cross-entropy at the first answer token. For episode $i$ with presence question $x_i$, label $y_i$ and weight $w_i$, and with $s_v$ the yes/no log-odds of the edited model,
\begin{equation}
\mathcal{L}(v) = \sum_i w_i\, \mathrm{CE}\big(s_v(x_i), y_i\big).
\label{eq:s11-loss}
\end{equation}
Training runs 1{,}200 steps of 4 episodes with AdamW (learning rate $10^{-3}$), about 24 minutes for Qwen3-VL-4B on one GPU. All training images get the same random rescale and re-encoding, which removes a file-format cue in the inpainted negatives. Sec.~\ref{supp:s2-protocol} lists which data informed which choice; EgoObjects was built after every edit was trained.

\subsection{Results per dataset and seed}
\label{supp:s11results}

\paragraph{The cost nearly vanishes on every dataset and seed.} \past brings the ranking cost to within 1.4 points of zero on all four datasets and three seeds (\cref{fig:s11fixres}a); the base model's cost is $-10.9$, $-4.4$, $-27.8$ and $-11.7$ on ConCon-Chi, PODS-val, CORe50 and EgoObjects. On EgoObjects, which no choice used, hard AUC with the place rises from 66.8 to 93.2--94.2. On the reference swap with the place, \past gets 45.8\% of CORe50 groups right, against 6.5\% for the base model (\cref{supp:s7}).

\paragraph{Two baselines without training leave the cost} on ConCon-Chi, PODS-val and CORe50. \emph{Contextual calibration}~\cite{zhao2021calibrate} subtracts the yes-minus-no logit $s_{\text{grey}}$ that the model gives to the same words with both photos grey ($s_{\text{cal}} = s - s_{\text{grey}}$). Its costs are $-10.8$ [$-14.3$, $-5.0$], $-4.4$ [$-7.2$, $-2.0$] and $-25.9$ [$-31.2$, $-20.9$]. \emph{Mean-difference steering}~\cite{turner2023caa} adds the mean filler-minus-place difference to the attention outputs of layers 13--19, the blocks that write the place (\cref{supp:s10}), at the question tokens. Its costs are $-10.6$ [$-14.7$, $-5.1$], $-4.4$ [$-6.4$, $-2.5$] and $-25.0$ [$-29.9$, $-20.1$].

\paragraph{Better matching does not explain all of the gain.} Much of the rise is better matching in general: with no place stated, CORe50 hard AUC also rises, from 67.5 to 95.6. Better matching alone does not remove the cost, though: base pairs that already match at 90 or more still lose 6.3 points (\cref{supp:s4}). And \past trained without old-spot lookalikes, where nothing rewards discounting the reference background, still removes the CORe50 cost at a hard AUC of only 79.8, so this is not a ceiling effect. In an ablation, vectors added only to the photo tokens, instead of the text tokens \past uses, also remove most of the cost (CORe50 $-1.4$ [$-2.0$, $-0.9$]), so the edit need not act on the place words.

\needspace{5\baselineskip}
\subsection{Trained baselines, ablations and variants}
\label{supp:s11baselines}

\paragraph{Rank-1 LoRA matches \past by our preset rule.} Its CIs overlap those of \past on hard AUC and same-spot acceptance on all four sets. So a small trained edit of either kind removes the cost, while the untrained baselines do not (\cref{supp:s11results}). \past is the steering form of such an edit: 13 vectors added to the hidden states of the frozen model, with no weight changed. Edits after the heads (layers 24--29) or at a single layer fail. Edits limited to the heads do not fix the failure (\cref{supp:s10}).

\subsection{Side effects}
\label{supp:s11side}

\begin{figure}[!htbp]
\centering
\includegraphics[width=\linewidth]{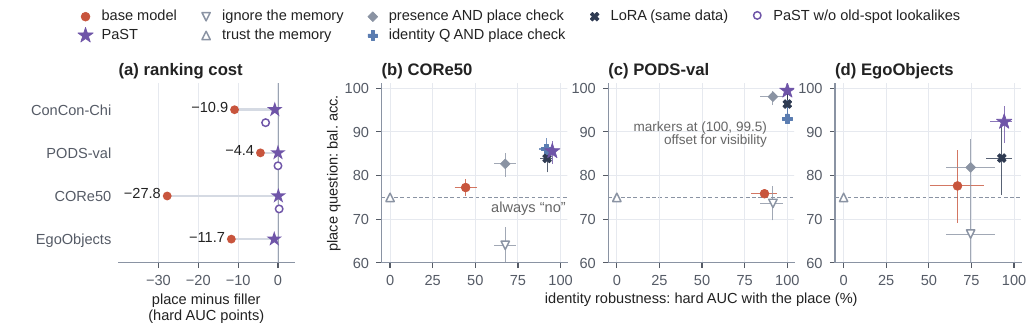}
\caption{\textbf{Only the trained edits, \past and LoRA, get both questions right on all three datasets.} (a) Ranking cost for the base model (coral), \past (stars; three seeds; EgoObjects: mean, whisker = range of seeds) and \past without old-spot lookalikes (hollow circles). (b--d) $x$: which object is the user's (hard AUC with the place). $y$: the place question ``Is my X \{place\} in this photo?'' (balanced accuracy, the mean accuracy over the four cases; dashed: always ``no'', which scores 75). Simple rules: ignore the memory, trust it alone, or ask the presence or identity question AND a one-photo place check. Seed 0; bars: 95\% CIs.}
\label{fig:s11fixres}
\end{figure}

\oldparagraph{\past is for presence questions; the place question improves.} For ``Is my X still there?'', the moved object should get ``no'', but \past says ``yes'' to it 52 to 61 points more often on CORe50 than the base model (\cref{tab:s11side}). So \past should be switched on only for presence questions, and a system must route the two kinds of question (\cref{supp:s9}). \past does not teach the model to ignore places: where the place \emph{is} the question, it beats the base model, whose scores sit near the always-``no'' floor of 75, on all three sets. Simple rules do not get both questions right (\cref{fig:s11fixres}); the identity question AND a one-photo place check comes close on CORe50 and PODS-val; it needs no training but asks two questions.

\begin{table}[!htbp]
\caption{\textbf{\past changes ``still there'' answers (a harm) and shifts answers toward ``no'', but improves the place question.} Ranges: three seeds. Single values: mean of three seeds (same spot, Yo'LLaVA) or seed 0. Shading marks a harm of 2 to 8 points (light) or of 8 or more (dark). Ego: EgoObjects. Place question: mean accuracy over the four cases, where always ``no'' scores 75; all three CIs are above 0.}\label{tab:s11side}
\vspace{3pt}
\centering\footnotesize
\setlength{\tabcolsep}{4pt}
\newcommand{\ci}[1]{{\scriptsize[#1]}}
\begin{tabular}{@{}llccll@{}}
\toprule
question & set & base & \past & change \ci{95\% CI} & reading\\
\midrule
``Is my X still there?'': & CORe50 & 12.0 & 63.7--73.0 & \dbig{$+51.7$ to $+61.0$} & harm\\
\quad yes to the moved & PODS-val & 55.6 & 91.1--97.8 & \dbig{$+35.6$ to $+42.2$} & harm\\
\quad object (\%) & ConCon-Chi & 26.4 & 44.2--54.3 & \dbig{$+17.8$ to $+27.9$} & harm\\
\midrule
presence: same spot, no place & CORe50 & 96.0 & 73.3 & \dbig{$-22.7$ \ci{$-30.3$, $-15.7$}} & harm\\
presence: own object, no place & Yo'LLaVA & 88.5 & 78.6 & $-9.9$ \ci{$-27.4$, $+3.3$} & unclear\\
presence: lookalike elsewhere, place & CORe50 & 4.0 & 13.3 & \dbig{$+9.3$ \ci{$+4.3$, $+15.0$}} & harm\\
``Is my X \{place\} in this photo?'' & CORe50 / PODS-val / Ego & 77.2 / 75.8 / 77.6 & 85.6 / 99.4 / 92.3 & $+8.3$ / $+23.6$ / $+14.7$ & better\\
\bottomrule
\end{tabular}

\end{table}

\paragraph{General skills.} With an equivalence margin $m$ fixed per benchmark (CI within $\pm m$), \past is equivalent to the base model on forced-choice MMStar ($-0.2$ [$-1.8$, $+1.2$], margin 2), Beyond3D~\cite{ma2026beyond3d} ($-0.09$, margin 2) and PerMIR~\cite{trivigno2026foundyou} retrieval ($-0.26$ mAP, margin 3). CoViP last-seen F1 ($-1.90$ [$-4.40$, $+0.70$]) and GSM8K ($-2.2$ [$-5.8$, $+1.2$]) are inconclusive. On POPE adversarial, recall falls from 84.5 to 76.9\% at an unchanged AUC (96.40 to 96.55), and accuracy on the first 500 items by 2.6 [0.4, 4.8].

\paragraph{A shift toward ``no''.} This POPE drop and the fall of same-spot acceptance from 96 to 73\% are a shift toward ``no''. The latter comes from the old-spot lookalikes among the negatives; without them it stays at 93 to 96\% while most of the place effect still goes.

\subsection{Other models}
\label{supp:s11models}

\paragraph{The recipe helps Qwen3-VL-8B but fails on Gemma-3-4B.} We train each edit on its own model (8-bit frozen base for 7B and 8B). On Qwen3-VL-8B, \past (three seeds) keeps the ranking cost to at most 1.2 points on ConCon-Chi, PODS-val and CORe50. It lifts CORe50 hard AUC with the place from 53.6 to 90.7--93.5, but 10.7 points of ConCon-Chi moved-object acceptance are still lost to the place, and same-spot acceptance falls from 98.0 to 68.0--79.0\%. On EgoObjects, which no edit saw, the ranking cost shrinks from $-8.9$ [$-17.8$, $-2.1$] to $-2.0$ [$-4.7$, $-0.3$]. On Gemma-3-4B (one seed), \past lowers every ``yes'' rate and leaves the CORe50 cost at $-14.2$ [$-18.9$, $-9.3$] (base $-14.8$), also when trained without old-spot lookalikes. Vectors moved between models transfer unevenly, so each model needs its own training.

\section{Related work in full}\label{supp:s12}

\begin{figure}[!htbp]
\centering
\includegraphics[width=\textwidth]{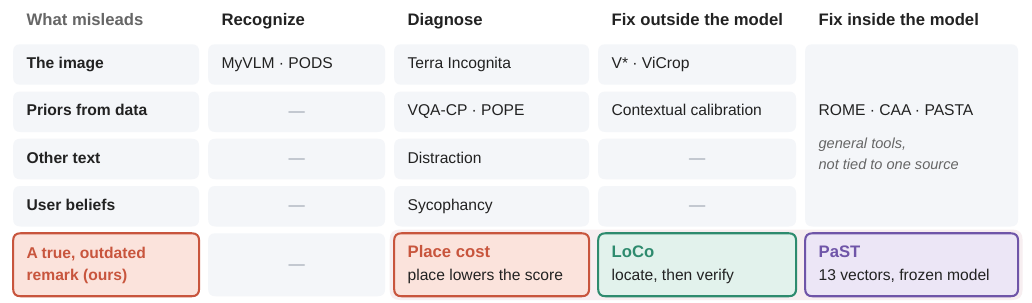}
\caption{\textbf{Prior work studies biases from the image or from conflicting text; we study a true remark from the user, and fix it outside and inside the model.} Rows: what misleads the model. Columns: what the work does. Each cell names one to three examples; the paragraphs below cite every work of each cell. Patching and steering methods (ROME, IOI, CAA, ITI, ReFT, PASTA) are general tools not tied to one source. Bottom row: our work.}
\label{fig:s12map}
\end{figure}

\paragraph{Personalized VLMs ask about recognition; we ask about the user's words.}
MyVLM~\cite{alaluf2024myvlm}, Yo'LLaVA~\cite{nguyen2024yollava}, RAP~\cite{hao2025rap} and PLVM~\cite{pham2025plvm} teach a VLM a user's object from a few photos; CoViP~\cite{oh2026covip} trains VLMs to use personal visual context (\cref{fig:s12map}). PODS~\cite{sundaram2025pods}, NearID~\cite{cvejic2026nearid} and FoundYou~\cite{trivigno2026foundyou} learn embeddings of object identity; the last two note that the background can leak into identity. They ask whether a model recognizes the user's object; we ask whether what the user says changes the answer, with a bias from the text, not the image, as the photos are identical in every pair we compare. Cropping a located region helps VLMs see small details~\cite{wu2024vstar,zhang2025vicrop,shao2024visualcot}; \loco uses it to compare two objects. A crop can also capture the wrong object, a failure studied in test-time augmentation~\cite{razmara2026safettaselectiveagreementawarefusion}.

\paragraph{Language priors and sycophancy.}
VQA models can answer from the question alone~\cite{goyal2017vqav2,agrawal2018vqacp}, large VLMs describe objects not in the image~\cite{rohrbach2018chair,li2023pope,leng2024vcd}, and image classifiers rely on backgrounds and co-occurring objects~\cite{beery2018terra,xiao2021noise,singh2020context}. Such a prior explains little of our failure in Qwen3-VL (\cref{supp:s5}), and contextual calibration~\cite{zhao2021calibrate} leaves the ranking cost (\cref{supp:s11}). Models are distracted by irrelevant context~\cite{shi2023distracted}, agree with what users believe~\cite{perez2023discovering,sharma2024sycophancy}, and follow text that conflicts with the image~\cite{deng2025words} or a user's pushback~\cite{li2025mmsy}. Related forms of contextual interference arise in text-steerable visual encoders~\cite{azizi2026pointing} and agents with competing instructions~\cite{razmara2026skill}. Our user suggests no answer and says only what is true.

\paragraph{Patching and steering, without marking the place.}
Activation patching finds the parts behind a behavior~\cite{meng2022rome,wang2023ioi}; steering adds vectors to hidden states~\cite{turner2023caa,liu2025vti,parekh2025l2s,saadatinia2026circuitsteer}, inference-time intervention shifts chosen heads~\cite{li2023iti}, and representation fine-tuning learns such interventions~\cite{wu2024reft}. The effect of a steering vector can depend on local curvature~\cite{azizi2026sharp}. PASTA~\cite{zhang2024pasta} lowers attention outside a span the user marks. In \past no training prompt mentions a place, no one marks the place words, and the vectors are learned, not mean differences, which leave the cost (\cref{supp:s11}).

\FloatBarrier
\end{document}